# DCSCI: A LiDAR-derived index of canopy structural complexity based on spherical directional representation

Yiya Qiao [1,2,3], Sheng Nie [1,2,3*], Cheng Wang [1,2,3], Xiaohuan Xi [1,2,3]

1. Key Laboratory of Digital Earth Science, Aerospace Information Research Institute, Chinese Academy of Sciences, Beijing 100094, China
2. International Research Center of Big Data for Sustainable Development Goals, Beijing 100094, China
3. University of Chinese Academy of Sciences, Beijing 100049, China

*Corresponding: niesheng@radi.ac.cn

# Abstract

Canopy structural complexity (CSC) describes 3D foliage and branch arrangement and influences forest biodiversity, habitat, and productivity. Existing LiDAR indices may underrepresent directionality and be sensitive to scale, orientation, plot boundaries, and terrain. We propose the Directional Canopy Structural Complexity Index (DCSCI), which characterizes canopy structure from angular distributions in a spherical-coordinate framework. Projected onto a unit sphere, canopy points are analyzed using effective-sector volume normalization, spherical kernel density estimation, and relative entropy against a domain-specific uniform reference to quantify directional evenness. Boundary-aware, terrain-adaptive domains accommodate different plot geometries and sloping terrain without height normalization. We evaluated DCSCI using 1,037 field LiDAR plots from 10 sites spanning temperate, subtropical, and tropical forests in China and the United States, plus simulated data and projection-equivalent scenes. DCSCI increased with canopy density and vertical stratification and was higher in shorter multilayer than taller single-layer stands, suggesting reduced confounding by canopy height. For scenes with identical XY, XZ, and YZ distributions, canopy entropy (CE) was identical but DCSCI differed, indicating additional information on 3D canopy arrangement. DCSCI was stable to azimuthal rotation (relative range <=0.040%) and correlated with canopy cover ($R^2 = 0.50$), while retaining variation near cover saturation. The DCSCI-CE relationship strengthened when canopy height was constrained, indicating different sensitivities to vertical extent. DCSCI provides a geometrically consistent measure of canopy directional spread and evenness, potentially linking plot-scale point clouds with footprint-scale laser observations.

**Keywords**: LiDAR; Point cloud processing; Canopy structural complexity; Spherical projection; Directional distribution

# 1. Introduction

Forests constitute the largest carbon reservoir in terrestrial ecosystems (Zhu et al., 2025) and play a critical role in regulating the global carbon balance and maintaining the stability of the Earth’s climate system (Pan et al., 2011). Canopy structural complexity (CSC) is a key forest structural attribute that describes the three-dimensional (3D) arrangement and spatial heterogeneity of branches, stems, and foliage (de Conto et al., 2026; Zhao et al., 2026). Increasing evidence indicates that CSC regulates the spatial allocation of light and water resources, thereby influencing forest productivity and stability, which in turn affects essential ecosystem functions such as carbon sequestration and storage (Hardiman et al., 2011; Pretzsch, 2014).

Traditionally, CSC has been quantified using coefficients of variation derived from field-measured tree attributes (Kane et al., 2010b), including tree height, diameter at breast height (DBH), and crown width. These metrics capture variation among individual trees and partially reflect stand-level heterogeneity. However, their applicability is constrained by limited plot scale (Chen et al., 2025; Leiterer et al., 2015), sparse sampling (Kane et al., 2010a), and the inherently low dimensionality of field observations. As a result, they are often insufficient to fully characterize the true 3D architecture of forest canopies, particularly for large-scale and spatially continuous applications. In contrast, LiDAR-derived point clouds provide detailed 3D structural information on entire tree crowns, offering a more comprehensive basis for CSC characterization (Cimdins et al., 2026; LaRue et al., 2020).

Currently, LiDAR-derived CSC indices can generally be categorized into three types: horizontal, vertical, and comprehensive indices (Hu et al., 2025). Horizontal indices describe the lateral distribution of canopy elements, including canopy cover (Korhonen et al., 2011), leaf area index (LAI) (Bréda, 2003; Watson, 1947), canopy closure (Wang et al., 2025), and gap-related metrics (Brokaw, 1982; Kucbel et al., 2010; Runkle, 1981, 1982; Schliemann and Bockheim, 2011; Seidel et al., 2015). Vertical indices are intended to capture canopy stratification and the vertical arrangement of its elements. Tree height represents the most direct descriptor of vertical structure (Zimble et al., 2003), while foliage height diversity (FHD) quantifies the distributional heterogeneity of foliage across vertical strata (Carrasco et al., 2019; MacArthur and MacArthur, 1961; Tang and Armston, 2019). The effective number of layers (ENL) further provides an ecologically interpretable measure of vertical structure complexity from the perspective of internal canopy space occupation (Ehbrecht et al., 2016).

Comprehensive indices integrate structural information across multiple dimensions to quantify canopy complexity more holistically. Among these, fractal dimension (FD) and canopy entropy (CE) are widely used. FD characterizes the space-filling capacity and geometric complexity of canopy structures across scales. Seidel (2018) proposed a holistic approach to the quantitative analysis of tree structure from LiDAR point clouds, utilizing fractal analysis to derive the box dimension of individual trees as an indicator of structural complexity. However, in subsequent simulations of stand structures under varying density conditions, Seidel et al. (2019) identified a generally positive relationship between FD and tree density, while also showing that FD may become insensitive to further increases in density, exhibiting stable, saturated, or even declining values at higher stand densities. From a spatial perspective, canopy structural complexity reflects the heterogeneity and arrangement of canopy elements within 3D space. Entropy, as a measure of distributional uncertainty, is well suited to this purpose because more complex canopies generally exhibit a greater diversity of spatial configurations and a less ordered distribution of canopy components. To improve the robustness of probability density estimation and mitigate the influence of unequal sampling probabilities of canopy elements at different locations among LiDAR systems, Liu et al. (2022b) developed the canopy entropy (CE) index using Mann-Kendall test-based resampling, kernel density estimation, and projections onto three orthogonal planes.

Despite these advances, existing indices are subject to several limitations. First, projection-based CSC indices commonly represent a 3D canopy distribution through a small set of fixed Cartesian planes. However, the projected point distributions on the XY, XZ, and YZ planes do not uniquely determine the underlying 3D arrangement. Distinct 3D canopies may therefore share the same three orthogonal projections and remain indistinguishable to indices constructed solely from these projections. Moreover, because the projection planes are tied to fixed Cartesian axes, rotating the same canopy structure around the vertical axis can alter the projected point-density patterns and the resulting index values. Second, widely used entropy-based CSC indices may be sensitive to the geometric scale of the observation domain. Because differential entropy depends on spatial extent, changes in canopy domain size can affect index values even when the relative internal arrangement of canopy elements remains similar. Although absolute canopy dimensions, including height, are ecologically meaningful, their coupling with distributional heterogeneity may complicate comparisons of relative internal organization among stands with contrasting heights, growth forms, or plot supports. The strong relationships between CE and canopy height reported in previous studies (de Conto et al., 2024; Jin et al., 2026) may partly reflect this scale dependence. Third, there is a mismatch in spatial support between CSC indices derived from ground observations and LiDAR measurements collected at the footprint scale from spaceborne platforms. Some existing approaches compute structural indices within square plots (Liu et al., 2024), whereas the Global Ecosystem Dynamics Investigation (GEDI) acquires observations over circular footprints with finite vertical extent, resulting in a geometric inconsistency in which structural information from plot corners is included in square-based indices but absent from waveform signals. Furthermore, even within circular plots (de Conto et al., 2024), conventional projection-based indices may introduce estimation biases due to the non-uniform radial optical depth inherent in cylindrical geometry. Finally, most current indices rely on height-normalized point clouds to account for terrain effects (Cimdins et al., 2026; Jin et al., 2026; Liu et al., 2022a; Prakash et al., 2025; Walter et al., 2021). Although this preprocessing simplifies topographic variability, it introduces non-rigid geometric transformations that may distort the intrinsic spatial relationships among canopy elements, leading to biased estimates of structural complexity in sloping environments. Liu et al. (2017) empirically demonstrated this potential issue by showing that topographic normalization vertically condenses and distorts the plant area index (PAI) profile, thereby altering the spatial distribution of plant area density.

To overcome these limitations, we propose the Directional Canopy Structural Complexity Index (DCSCI), a LiDAR-derived descriptor that represents canopy organization as directional probability distributions on the unit sphere. Canopy space is discretized into sectors with equal solid angles, and point densities are normalized by the effective volume of each sector. The resulting directional density fields are smoothed using spherical kernel density estimation and evaluated through relative entropy with respect to a uniform reference defined over the valid angular domain. This formulation is designed to quantify canopy directional evenness, reduce direct sensitivity to absolute spatial extent and azimuthal orientation, and accommodate different plot geometries and sloping terrain through an adaptable effective domain. We evaluated DCSCI using 1,037 LiDAR plots acquired in the field from 10 forest sites, together with controlled simulations. The analyses were organized to address three questions: (1) does DCSCI respond to interpretable changes in horizontal density and vertical stratification, retain structural information not represented by three fixed orthogonal projections, and remain stable under azimuthal rotation? (2) how does DCSCI relate to existing CSC indices, and what differences in structural sensitivity emerge in comparisons with canopy cover under saturation, canopy entropy across contrasting canopy heights, and fractal dimension under different terrain and preprocessing conditions? (3) can the effective domain formulation be transferred across plot supports and adapted to sloping terrain without deforming the original point cloud?

# 2. Data

## 2.1 Field-acquired LiDAR point clouds

The LiDAR point cloud dataset used in this study comprised data from ten study areas in China and the United States (Figs. 1a, b). Data from the Chinese sites were acquired using UAV LiDAR and handheld LiDAR systems. The UAV LiDAR data were collected with a RIEGL miniVUX-1 laser scanner mounted on a UAV platform, whereas the handheld point clouds were acquired with a SLAM100 laser scanner developed by Shenzhen Feima Robotics Co., Ltd. Data from the U.S. sites were obtained from publicly available airborne LiDAR products provided by the National Ecological Observatory Network (NEON).

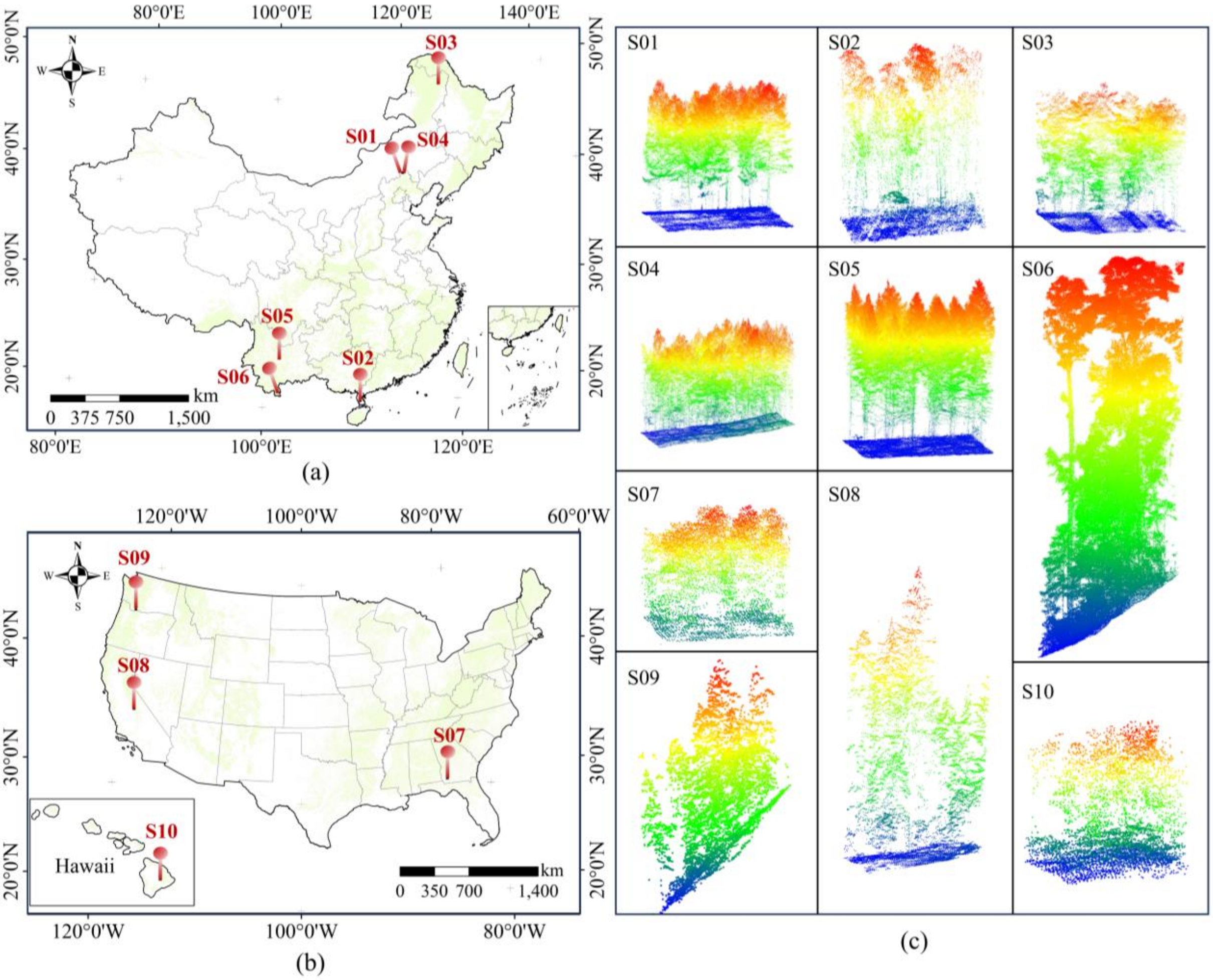

**Fig. 1.** Overview of study areas. (a) Location of the study areas in China, with 2023 forest cover data from Liu et al. (2026) as the base map; (b) locations of the study areas in the United States, with a land cover map from the North American Land Change Monitoring System as the base map; (c) example point clouds of individual plots from each study area.

The selected study areas differed substantially in species composition, canopy height, stand structure, and topographic conditions. The dataset included relatively homogeneous planted forests as well as structurally complex natural forests with dense understory layers and pronounced vertical stratification. This diversity provided a broad basis for evaluating the performance and generalizability of the proposed DCSCI framework across different forest types, acquisition settings, and terrain conditions.

The raw point clouds were clipped into standardized 20 × 20m plots, and incomplete plots located at the edges of the study areas were excluded. A total of 1,037 valid plots were retained for subsequent analyses. For each plot, the point cloud was classified into ground and canopy points using the Cloth Simulation Filtering (CSF) algorithm (Zhang et al., 2016), with the classification labels provided in the NEON point cloud products used as a reference for the U.S. plots. Plot slope was then determined by fitting a plane to the ground points using principal component analysis (PCA). Detailed information on the study areas and plots, including site location, tree species, point density, number of plots, maximum canopy height, plot slope, and data acquisition method, is summarized in Table 1.

Table 1. Summary of the forest plot dataset.

| Study area | Site | Tree species | Point density (pts/$m^2$) | Number of plots | Maximum canopy height within plot (m) | Plot slope (°) | Data acquisition method |
| --- | --- | --- | --- | --- | --- | --- | --- |
| S01 | Saihanba, Hebei, China | *pinus sylvestris* | 698.4 | 44 | 16.1-23.0 | 0.2-2.2 | UAV LiDAR |
| S02 | Leizhou, Guangdong, China | eucalyptus | 200.8 | 117 | 23.2-32.1 | 0.3-7.5 | |
| S03 | Cui feng, Heilongjiang, China | white birch | 1274.5 | 115 | 12.6-21.7 | 1.4-16.5 | |
| S04 | Saihanba, Hebei, China | larch | 1107.5 | 85 | 13.2-26.7 | 0.5-14.3 | |
| S05 | Chuxiong, Yunnan, China | fir | 372.0 | 51 | 20.4-27.3 | 0.6-8.4 | |
| S06 | Xishuangbanna, Yunnan, China | *Parashorea chinensis* H. Wang | 4663.9 | 30 | 40.7-79.9 | 32.4-46.0 | Handheld LiDAR |
| S07 | JERC, Baker County, Georgia, USA | longleaf pine, oak | 12.3 | 110 | 18.5-29.9 | 0.1-4.9 | Airborne LiDAR |
| S08 | SOAP, Fresno County, California, USA | ponderosa pine, incense cedar, oak | 33.1 | 145 | 24.4-62.6 | 0.9-19.5 | |
| S09 | WREF, Skamania County, Washington, USA | Douglas-fir, western hemlock | 15.9 | 210 | 19.7-69.3 | 7.3-55.6 | |
| S10 | PUUM, Hawaii County, Hawaii, USA | ʻōhiʻa, koa | 14.5 | 130 | 17.6-31.0 | 0.1-25.1 | |

Differences among LiDAR platforms and their acquisition parameter settings may lead to inconsistent sampling probabilities of canopy elements across height layers. To reduce this effect, the field-acquired point clouds and the simulated point clouds were resampled using the iterative Mann-Kendall (MK) test-based method proposed by Liu et al. (2022b).

## 2.2 Simulated LiDAR point clouds

Field-acquired LiDAR plots provide realistic observations of forest structure, whereas simulated stands allow specific structural dimensions to be varied systematically and interpreted separately. We therefore generated a series of simulated datasets spanning gradients in horizontal density, vertical canopy stratification, and absolute canopy height. A separate set of projection-equivalent scenes was constructed to assess whether the spherical directional representation could distinguish 3D arrangements with identical XY, XZ, and YZ point distributions.

### 2.2.1 Simulated plots with constant maximum canopy height

A density-stratification matrix comprising nine 20 × 20m plots was established, with maximum canopy height held constant across all plots. This matrix used a low-density, single-layered stand structure as the baseline, and structural complexity was progressively increased along two dimensions. Specifically, in the horizontal dimension, three density levels, low, medium and high were defined by randomly adding individual trees. Along the vertical dimension, single-layered, two-layered and three-layered canopy structures were generated by introducing tree species at different height classes. Three tree types were selected as construction units, with model templates sourced from the CGTrader database: *Acer saccharinum* (#4606419), *Gleditsia triacanthos* (#3038149), and a conifer tree type (#5290201). These templates were scaled in Python, resulting in triangular mesh models of the desired dimensions: the *Acer saccharinum* model was 4.0m tall with a crown width of 2.3 m, the *Gleditsia triacanthos* model was 13.0m tall with a crown width of 7.9m, and the conifer model was 8.0m tall with a crown width of 4.4m. It should be noted that the tree height and crown width values above are not intended to represent the actual biological characteristics of these species, but were used only as geometric parameters for constructing stands with different structural configurations. The corresponding point clouds are obtained by uniformly sampling points from the models (Liu et al., 2022b), with a sampling density of 256 points/$m^2$. Point clouds for the simulated plots are shown in Fig. 2.

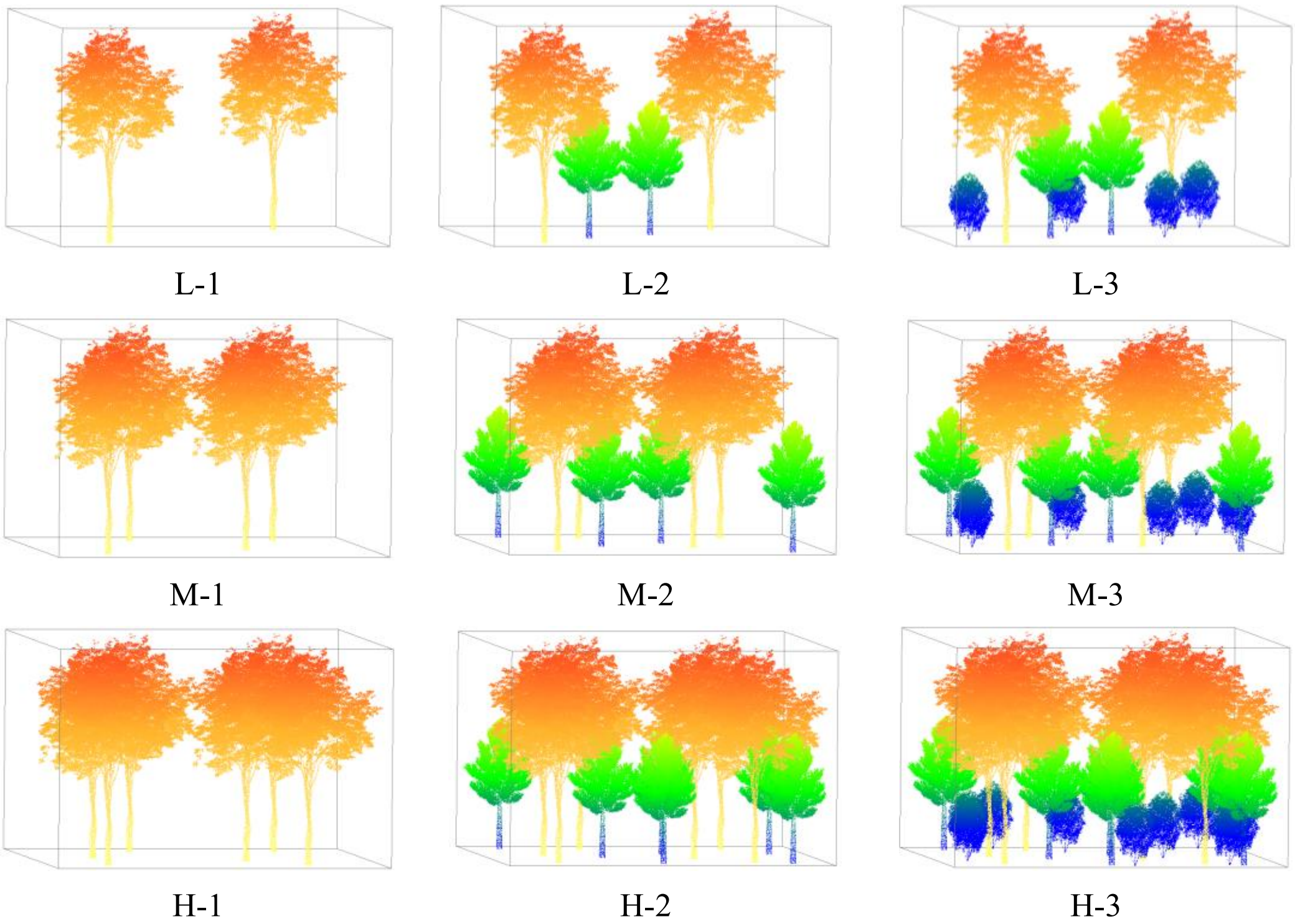

**Fig. 2.** Simulated stands with different combinations of horizontal density and vertical stratification.

### 2.2.2 Simulated plots with variable maximum canopy height

To further evaluate whether the indices exhibit potential scale dependence, we designed additional data with different absolute heights (Fig. 3).

Geometric primitives were employed to simulate regularly arranged plantation scenes (20 × 20m). To represent the fundamental structural characteristics of the individual tree, the crown and trunk were abstracted as an ellipsoid and a slender cylinder, respectively (Holmgren and Lindberg, 2013). Group A comprises three representative hierarchical settings. While A-1 displays a lower absolute canopy height, it features a more complex three-layer vertical structure through an interlaced arrangement. In contrast, A-2 and A-3 exhibit greater absolute heights but are characterized by a simpler two-layer configuration, consisting only of high and medium classes.

To better reflect the structural attributes of high-stature natural stands, an additional, significantly taller tree model was introduced. Specifically, a model of *Macrozamia moorei* (sourced from the CGTrader database, #3782979) was utilized, exhibiting a palm-like morphology with a height of 25.0m and a crown width of 8.6 m. By varying stand density, two experimental groups were established: a low-density group (Group B) and a high-density group (Group C). B-1 and C-1 employ a single height class of the Macrozamia model, spanning a substantial vertical extent yet offering limited stratification. Conversely, B-2 and C-2 feature a distinct two-layer vertical configuration composed of short-statured tree models.

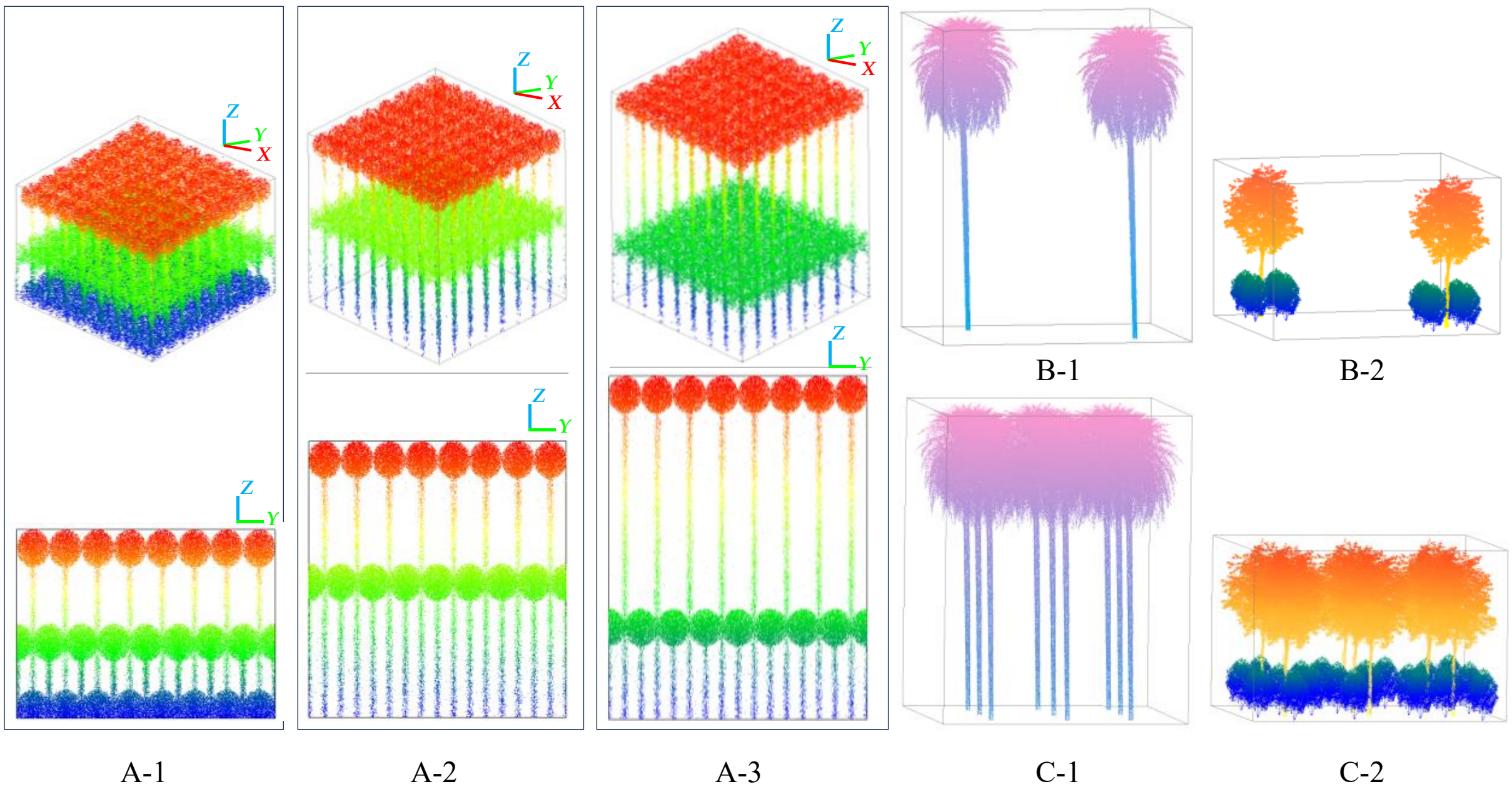

**Fig. 3.** Simulated stands with contrasting canopy heights.

### 2.2.3 Projection-equivalent canopy scenes with distinct 3D arrangements

To evaluate structural information not resolved by three orthogonal projections, we constructed six pairs of canopy scenes with identical XY, XZ, and YZ point distributions but distinct joint 3D arrangements (Fig. 4). Within each pair, point number, plot extent, maximum canopy height, and sampling density were held constant. All scenes covered 20 × 20 m, with maximum heights of 33.5, 28.7, 28.0, 30.2, 33.9, and 29.1 m for PE1-PE6, respectively.

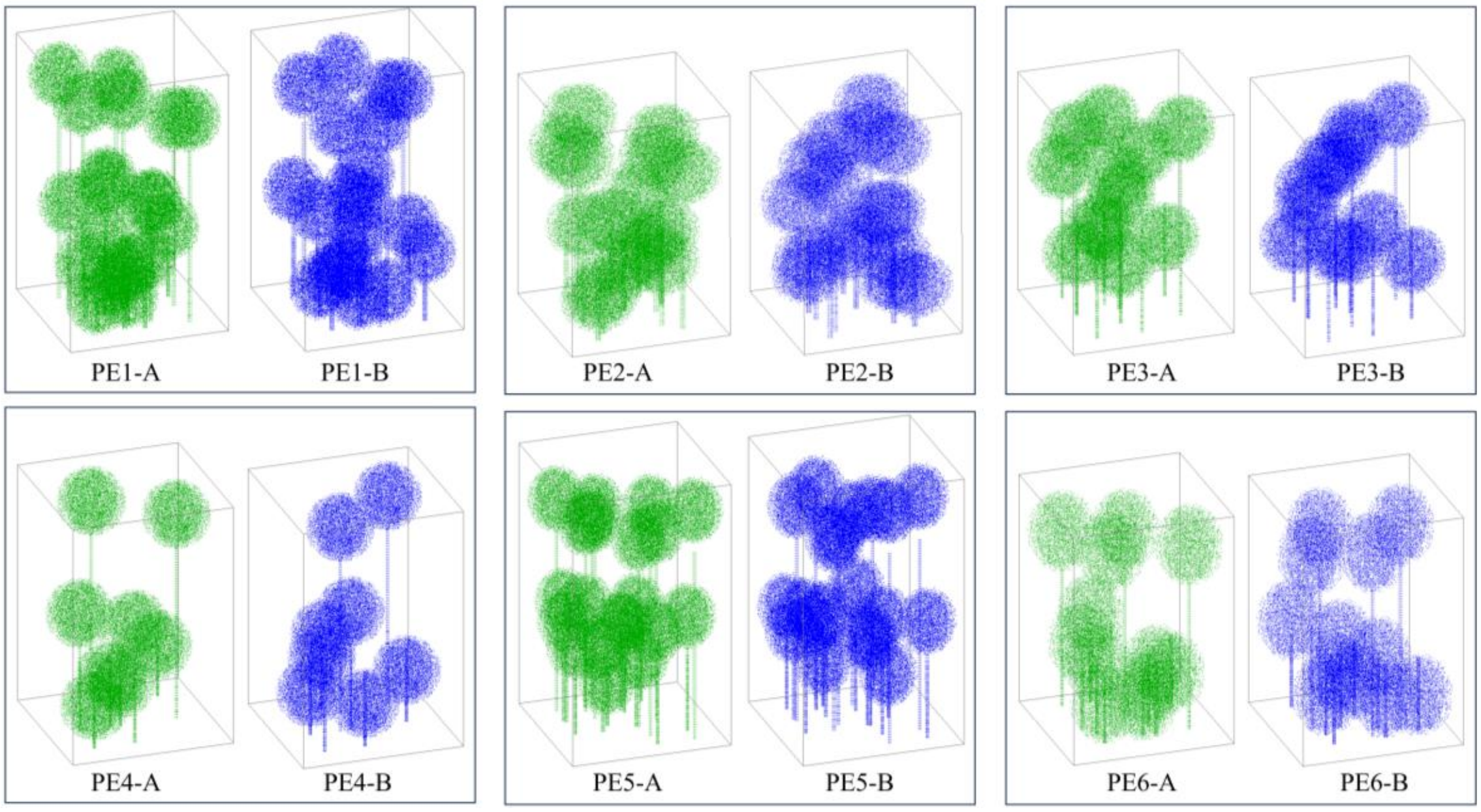

**Fig. 4.** Six pairs of projection-equivalent canopy scenes with distinct 3D spatial configurations.

# 3. Methods

Many existing LiDAR-derived CSC indices are formulated in a Cartesian coordinate system. For instance, CE quantifies 3D spatial heterogeneity by integrating projections onto three orthogonal planes (XY, YZ, and XZ), as shown in Fig. 5a. Although this approach incorporates information from multiple planar views, it remains tied to a small number of predefined, axis-aligned directions and therefore cannot explicitly represent the continuous directional variation of canopy structure. Inspired by hemispherical canopy observations and directional gap-fraction analysis, this study introduces a spherical directional representation of canopy structure. However, DCSCI is formulated as a probability-distribution-based descriptor rather than as a gap-fraction or simple angular-occupancy metric. Specifically, each canopy point is represented by its radial distance and angular direction relative to an observation origin in a spherical coordinate system ($\theta$, $\varphi$, $r$) (Fig. 5b). Point counts in equal-solid-angle sectors are normalized by the corresponding effective sector volumes, and the resulting volume-normalized directional densities are used to estimate a continuous probability density function on the unit sphere. DCSCI then evaluates the departure of this directional probability density from a uniform reference over the effective angular domain, thereby characterizing how broadly and evenly canopy elements are distributed across directions.

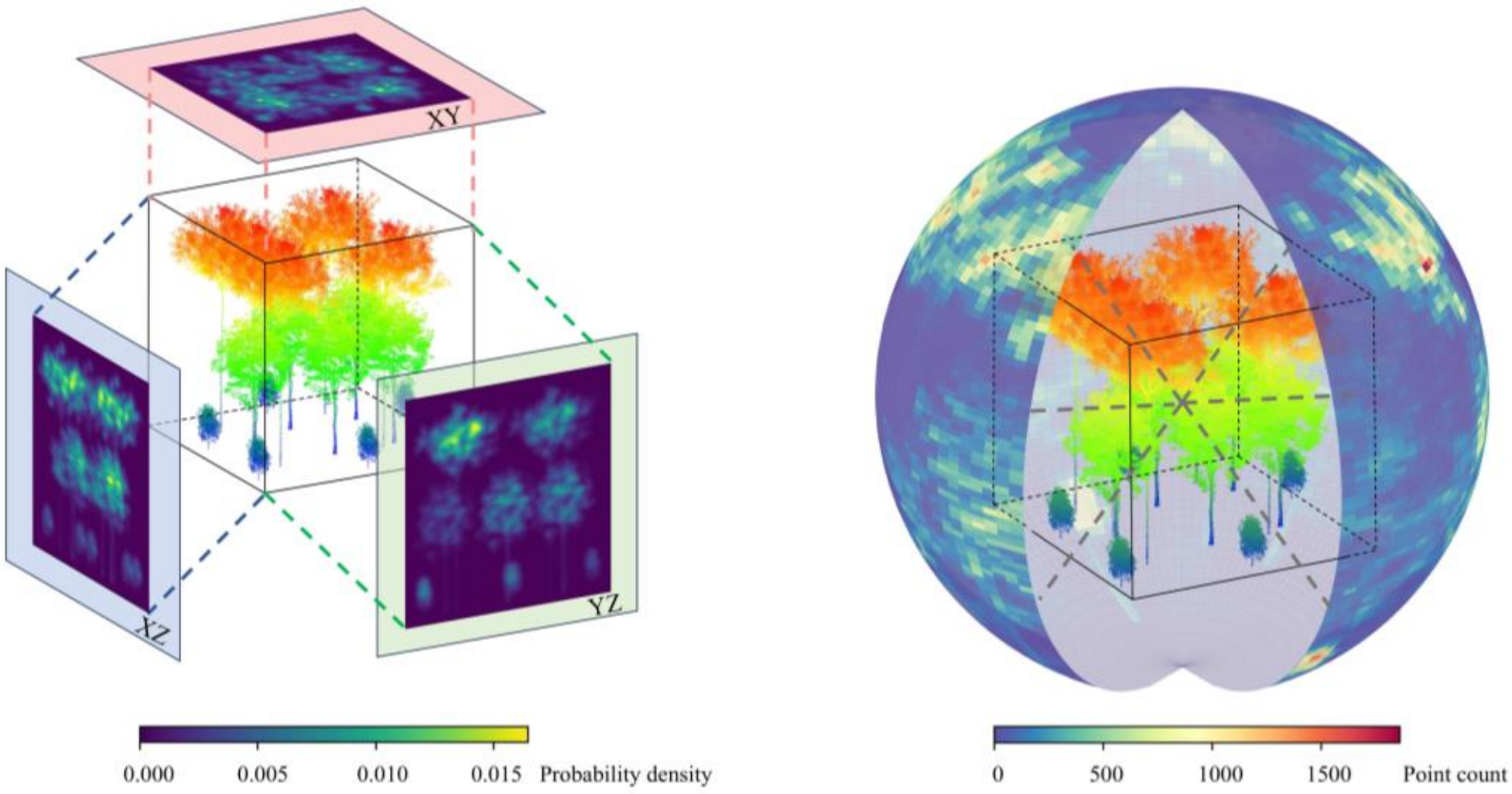

(a) (b)

**Fig. 5.** Conceptual schematics of (a) CE and (b) the proposed DCSCI.

A single observation point may not fully represent canopy organization because directional occupancy can differ among bottom-up, internal, and top-down perspectives. We therefore used three representative viewpoints, namely the base-surface center, the geometric center, and the top-surface center, and fused their directional complexity scores. The base-surface center provides an upward-looking angular description analogous to hemispherical canopy observations and can help characterize gap configuration viewed from below; the geometric center captures within-canopy directional filling and void patterns; and the top-surface center provides a complementary downward-looking description of angular occupancy from above the canopy. Integrating these three viewpoints allows DCSCI to summarize complementary angular occupancy patterns across the canopy volume.

## 3.1 Derivation and calculation of DCSCI

By treating the selected observation points as the origins of local spherical coordinate systems, the method encodes the point cloud in the form of a directional distribution on the unit sphere, thereby capturing the direction-dependent spatial patterns of the canopy. The calculation of the proposed Directional Canopy Structural Complexity Index (DCSCI) comprises four main steps (Fig. 6): (1) defining the spherical origin and transforming the point cloud from Cartesian to spherical coordinates; (2) discretizing the spherical domain and generating a volume-normalized point density descriptor; (3) estimating the spherical probability density using the von Mises-Fisher (vMF) kernel function and computing spherical differential entropy; and (4) introducing the KL divergence and performing an exponential transformation, followed by a multi-viewpoint integration to obtain DCSCI.

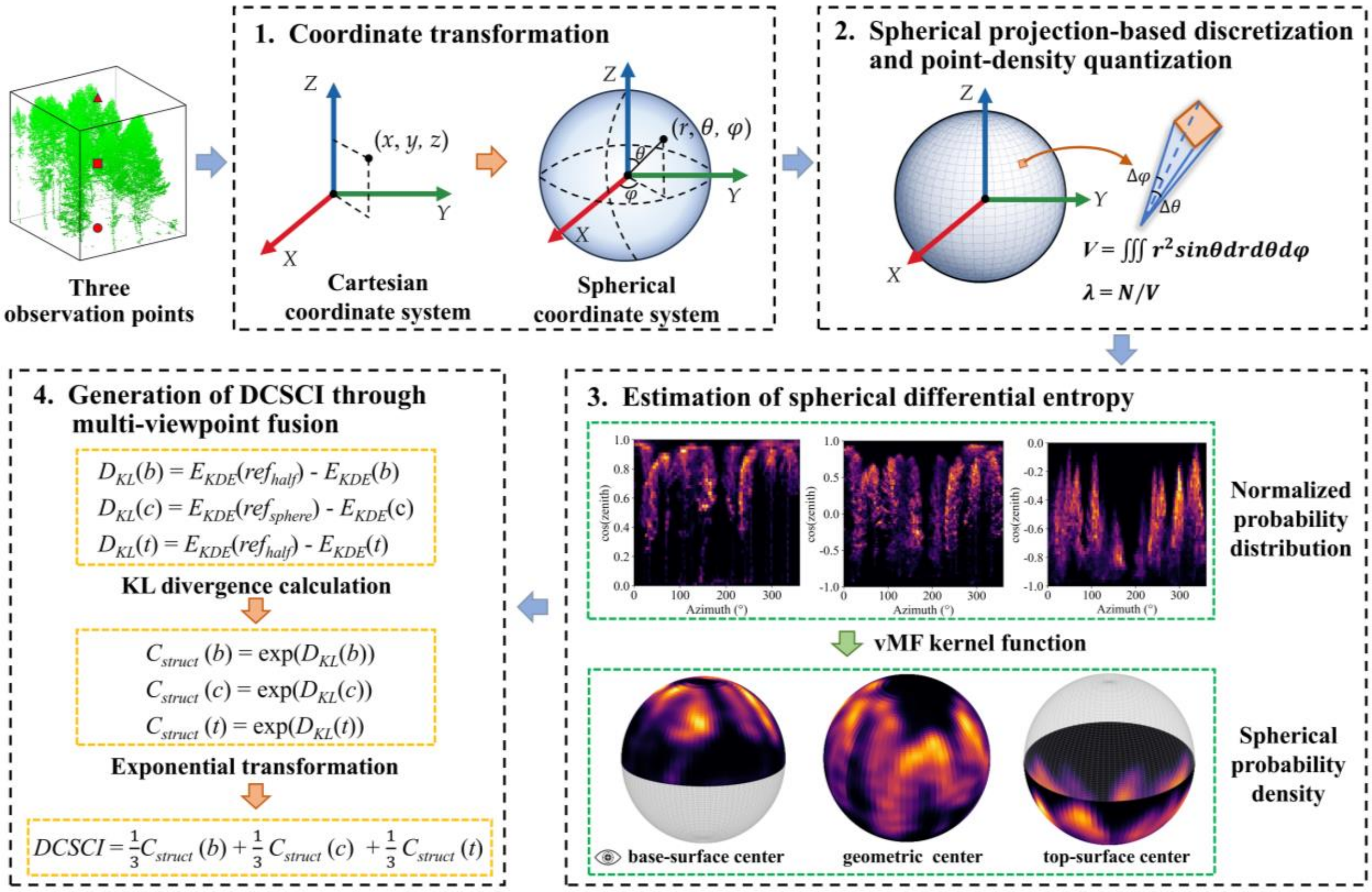

**Fig. 6.** The flowchart of the DCSCI calculation.

### 3.1.1 Coordinate system transformation

To characterize canopy structure in a direction-dependent manner, the canopy point cloud was transformed from Cartesian coordinates to spherical coordinates. The observation point $(x_o, y_o, z_o)$ was defined as the origin of the spherical coordinate system, so that each canopy point could be represented by its radial distance and angular direction relative to this origin. Each canopy point $(x, y, z)$ was converted to spherical coordinates $(r, \theta, \varphi)$ according to Eq. (1), where $r$ represents the radial distance, $\theta$ denotes the zenith angle, and $\varphi$ denotes the azimuth angle. By representing points in terms of radial distance and angular direction, this transformation provided the coordinate basis for subsequent angular analysis and reduced the dependence of structural characterization on predefined Cartesian axes.

$$
\begin{cases}
\Delta x = x - x_o, \Delta y = y - y_o, \Delta z = z - z_o \\
r = \sqrt{(\Delta x)^2 + (\Delta y)^2 + (\Delta z)^2} \\
\theta = \arccos \dfrac{\Delta z}{r} \\
\varphi = \operatorname{atan2}(\Delta y, \Delta x)
\end{cases} \tag{1}
$$

### 3.1.2 Spherical projection-based discretization and point-density quantization

To ensure uniform and comparable directional sampling, an equal-solid-angle discretization scheme was adopted. Specifically, for the full sphere, the zenith angle ($\theta$) was partitioned into $N$ intervals with uniform spacing in $\cos(\theta)$, while the azimuth angle ($\varphi$) was uniformly divided into $N$ angular intervals. This partitioning ensured that each angular sector subtended the same solid angle, thereby avoiding the oversampling near the poles that is inherent in traditional latitude-longitude grids. The following derivation is presented for the case in which the observation point was located at the base-surface center.

The differential volume element in spherical coordinates is given by $dV = r^2 \sin\theta dr d\theta d\varphi$, and the volume $V(A)$ associated with an arbitrary angular sector $A = \{(\theta, \varphi) \mid \theta \in [\theta_1, \theta_2], \varphi \in [\varphi_1, \varphi_2]\}$ is expressed as Eq. (2).

$$
V(A) = \int_{\varphi_1}^{\varphi_2} \int_{\theta_1}^{\theta_2} \int_{r=0}^{r_{\max}(\theta,\varphi)} r^2 \sin\theta dr d\theta d\varphi = \frac{1}{3} \int_{\varphi_1}^{\varphi_2} \int_{\theta_1}^{\theta_2} r_{\max}(\theta, \varphi)^3 \sin\theta d\theta d\varphi \tag{2}
$$

A spatial domain was defined as $D = \{(x, y, z) \mid x \in [-L, L], y \in [-L, L], z \in [0, H]\}$, where $L$ denotes half of the plot side length ($L$ = 10m) and $H$ denotes the maximum height of the domain. A ray originating from the origin ($r = 0$) was then considered. The ray propagated along the direction ($\theta$, $\varphi$) until it intersected the boundary of the spatial domain:

(1) If the first intersection occurred at the top surface ($z = H$), the radial distance was given by $r = \dfrac{H}{\cos\theta}$;

(2) If the first intersection occurred at one of the side planes ($x = \pm L$), then $r = \dfrac{L}{|\sin\theta \cos\varphi|}$;

(3) If the first intersection occurred at one of the side planes ($y = \pm L$), then $r = \dfrac{L}{|\sin\theta \sin\varphi|}$.

Consequently, $V(A)$ can be written as Eq. (3).

$$
V(A) = \frac{1}{3} \int_{\varphi_1}^{\varphi_2} \int_{\theta_1}^{\theta_2} (\min(\frac{H}{\cos\theta}, \frac{L}{|\sin\theta \cos\varphi|}, \frac{L}{|\sin\theta \sin\varphi|}))^3 \sin\theta d\theta d\varphi \tag{3}
$$

The number of points falling within each angular sector was counted and denoted by $N_{ij}$, where $i$ and $j$ represent the indices of the zenith-angle bin and the azimuth-angle bin, respectively. To prevent differences in effective sector volume from being interpreted as structural variation, $N_{ij}$ was divided by the corresponding sector volume $V_{ij}$, yielding the volume normalized directional density $\lambda_{ij} = N_{ij} / V_{ij}$.

### 3.1.3 Estimation of spherical differential entropy

The probability $p_{ij}$ associated with each angular sector was obtained by normalizing the volume normalized directional density according to Eq. (4). The normalized probability distributions derived from the three observation points are shown in Fig. 7.

$$p_{ij} = \lambda_{ij} / \sum_{i,j} \lambda_{ij} \tag{4}$$

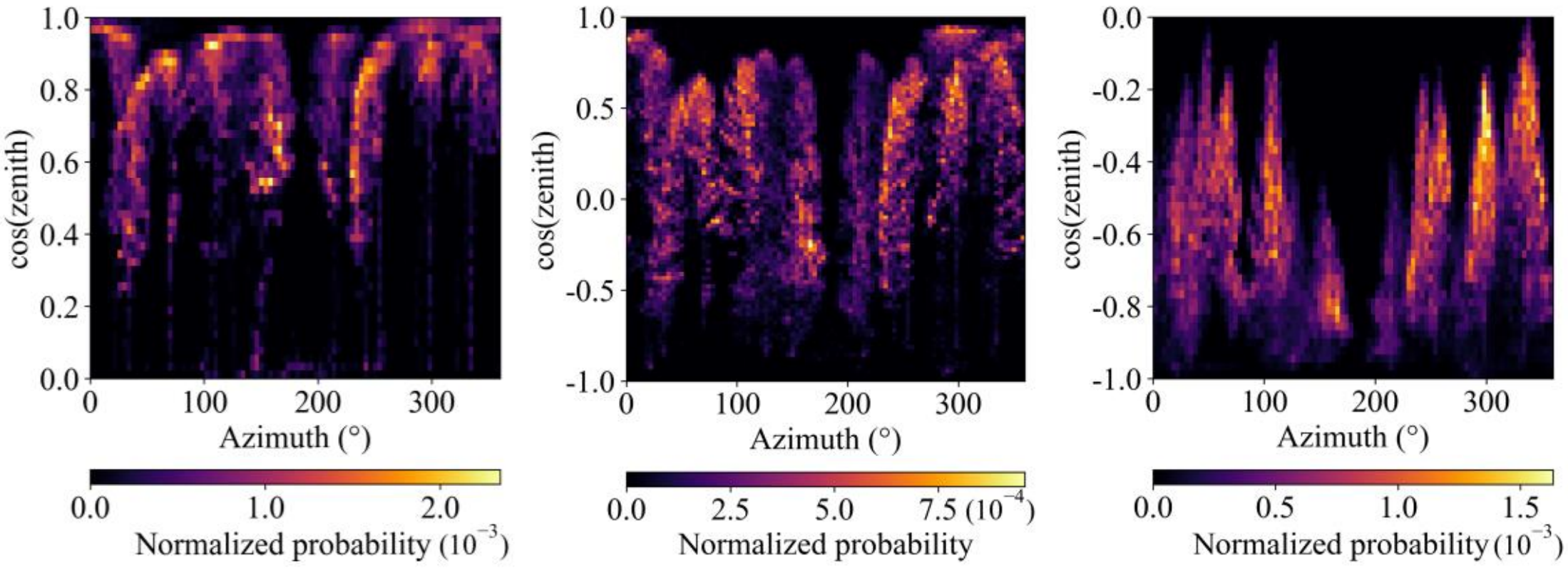

(a) (b) (c)

**Fig. 7.** Normalized probability distributions from three observation points. (a) Base-surface center; (b) geometric center; (c) top-surface center.

Discrete entropy quantifies uncertainty in sector probabilities but ignores adjacency among angular sectors. Therefore, two distributions with identical probability sets but different spatial arrangements on the sphere may have the same discrete entropy. To address this limitation, the discrete density observations on the spherical grid were used to estimate a continuous probability density function on the unit sphere via spherical kernel density estimation (KDE). This enabled spatial continuity and directional neighborhood information to be incorporated into the subsequent entropy analysis.

Each angular sector was represented by its central direction, which was then converted into a unit direction vector on the sphere. The point density within each sector was used as the weight assigned to the corresponding direction. Based on this directional representation, a von Mises-Fisher (vMF) kernel was employed to obtain a continuous spherical density estimate. The kernel density estimator was formulated as follows:

$$\hat{p}(\nu) = \sum_{i,j} \lambda_{ij} \exp[\kappa(\nu \cdot \nu_{ij} - 1)] \tag{5}$$

where $\nu \in \Omega$ denotes an arbitrary unit direction vector, and $\Omega \subseteq \mathrm{S}^2$ represents the effective domain, defined as a subset of the unit sphere $\mathrm{S}^2$ according to the given observation point. The concentration parameter $\kappa$ controls the smoothness of the kernel and is functionally equivalent to the bandwidth parameter used in KDE in Euclidean space.

Subsequently, the continuous probability density function was normalized over the effective domain $\Omega$ to obtain the standardized probability density function $p(v)$:

$$p(\nu) = \frac{\hat{p}(\nu)}{\int_{\Omega} \hat{p}(\nu) \mathrm{d}\Omega} \tag{6}$$

where $\mathrm{d}\Omega = \sin\theta d\theta d\varphi$ denotes the solid-angle element on the unit sphere. The normalized spherical probability density distributions derived from the three observation points are shown in Fig. 8.

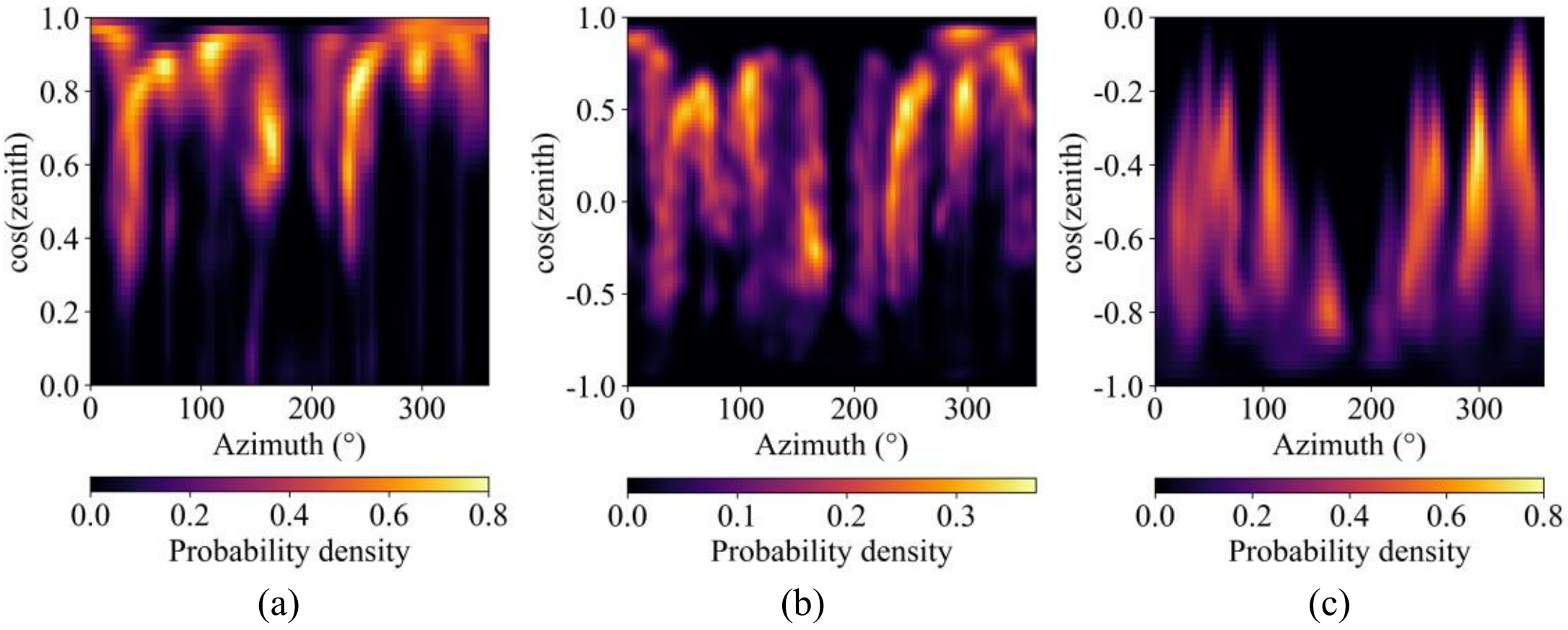

**Fig. 8.** Normalized spherical probability density estimated by vMF-KDE from three observation points. (a) Base-surface center; (b) geometric center; (c) top-surface center.

Finally, the spherical differential entropy of the directional distribution was calculated from the normalized probability density function as follows:

$$E_{KDE} = -\int_{\Omega} p(v) \ln p(v) \mathrm{d}\Omega \tag{7}$$

### 3.1.4 Generation of DCSCI through multi-viewpoint fusion

Using the method described above, canopy directional density fields were constructed from three observation points: the base-surface center, the geometric center, and the top-surface center. The effective domain varied with the observation location. When the observation point was located at the base-surface center, the canopy occupied the upper hemisphere. Conversely, when the observation point was located at the top-surface center, the canopy occupied the lower hemisphere. After discretization of the spherical domain into grid cells, the effective domains for the base- and top-surface observation points were identical. In contrast, the effective domain for the geometric-center observation point differed because the canopy structure spanned the entire sphere.

(1) KL divergence calculation

Given that spherical differential entropy is sensitive to the extent of the observation domain, Kullback-Leibler (KL) divergence was introduced to evaluate the observed directional distribution relative to a domain-specific uniform reference distribution. By quantifying the deviation from the corresponding maximum-entropy reference state within the same effective observation domain, this approach mitigates the influence of variations in domain extent. The continuous KL divergence is defined as Eq. (8).

$$D_{KL}(p \| u) = \int_{\Omega} p(v) \ln \frac{p(v)}{u(v)} \mathrm{d}\Omega \tag{8}$$

where $u(v)$ represents the reference probability density function. In this study, a uniform distribution defined over the effective directional domain, either a hemisphere or the entire sphere, was selected as the reference distribution, as shown in Eq. (9).

$$u(v) = \frac{1}{|\Omega|} \tag{9}$$

where $|\Omega|$ denotes the total solid angle of the effective directional domain, which is $2\pi$ for a hemisphere and $4\pi$ for the entire sphere. Substituting the uniform reference distribution in Eq. (9) into the KL divergence definition in Eq. (8) gives Eq. (10).

$$D_{KL}(p \,||\, u) = \ln|\Omega| - E_{KDE} \tag{10}$$

where $E_{KDE}$ denotes the spherical differential entropy estimated. For the uniform reference distribution, the corresponding differential entropy is given by Eq. (11). Therefore, the KL divergence can be equivalently expressed as the difference between the reference entropy and the estimated entropy, as shown in Eq. (12).

$$E_{KDE}(ref) = -\int_{\Omega} u(v) \ln u(v) \mathrm{d}\Omega = \ln|\Omega| \tag{11}$$

$$D_{KL}(p \,||\, u) = E_{KDE}(ref) - E_{KDE} \tag{12}$$

(2) Exponential transformation

To map the information-theoretic divergence onto a bounded structural complexity measure and to facilitate comparison with other entropy-based indices, an exponential transformation of the KL divergence was applied, i.e., $\exp(-D_{KL})$.

$$C_{struct} = \exp(-D_{KL}(p \,||\, u)) = \exp(E_{KDE} - E_{KDE}(ref)) \tag{13}$$

This transformation converts divergence from the uniform reference defined for the domain into a bounded angular similarity score ranging from 0 to 1. Larger values indicate that the directional probability density is more broadly and evenly distributed over the effective angular domain from the selected viewpoint.

(3) Construction of the index

DCSCI was defined as the mean of $C_{struct}$ across the three observation points, as shown in Eq. (14), where $C_{struct}(b)$, $C_{struct}(c)$ and $C_{struct}(t)$ correspond to the base-surface center, geometric center, and top-surface center, respectively.

$$\begin{aligned} DCSCI &= \frac{C_{struct}(b) + C_{struct}(c) + C_{struct}(t)}{3} \\ &= \frac{\exp(E_{KDE}(b) - E_{KDE}(ref_{half})) + \exp(E_{KDE}(c) - E_{KDE}(ref_{sphere})) + \exp(E_{KDE}(t) - E_{KDE}(ref_{half}))}{3} \end{aligned} \tag{14}$$

Although an analytical expression for the volume integral could, in principle, be derived from the piecewise formulation, the complex geometry of the plot boundary, particularly at the junctions between the top and side surfaces, requires extensive conditional logic. This would result in redundant computations and substantial computational overhead. To balance computational efficiency and numerical accuracy, a Monte Carlo ray-tracing method was utilized for volume simulation. The reliability of the simulation algorithm was evaluated against numerical results obtained using the adaptive Gauss-Kronrod quadrature implemented in QUADPACK. With 2,000,000 Monte Carlo samples, the simulated results agreed closely with the numerical reference solutions, with errors on the order of $10^{-4}$. Accordingly, this validated random sampling method was used for volume estimation. Specifically, random rays were sampled over the angular domain and traced from the origin until they intersected the plot boundary. For each ray, $r_{max}$ was defined as the Euclidean distance from the origin to the corresponding intersection point. For each angular sector $A$, the volume $V(A)$ was approximated using the Monte Carlo mean of $r^3_{max}$ for rays falling within that sector.

## 3.2 Terrain-adaptive effective domain for sloping terrain

To account for sloping terrain without deforming the canopy point cloud, DCSCI defines a terrain-adaptive effective domain. Specifically, the original model with a horizontal base (Fig. 9a) was redefined as an inclined-slope model fitted through principal component analysis (Fig. 9b), thereby establishing a terrain-adaptive spatial geometric framework. Accordingly, the positions of the three observation points were adjusted. The point $P_b$ was located at the geometric center of the fitted slope surface, and $P_t$ was situated at the geometric center of the top surface. $P_c$ was placed at the geometric center of the plot, with its elevation calculated as the mean elevation of $P_b$ and $P_t$.

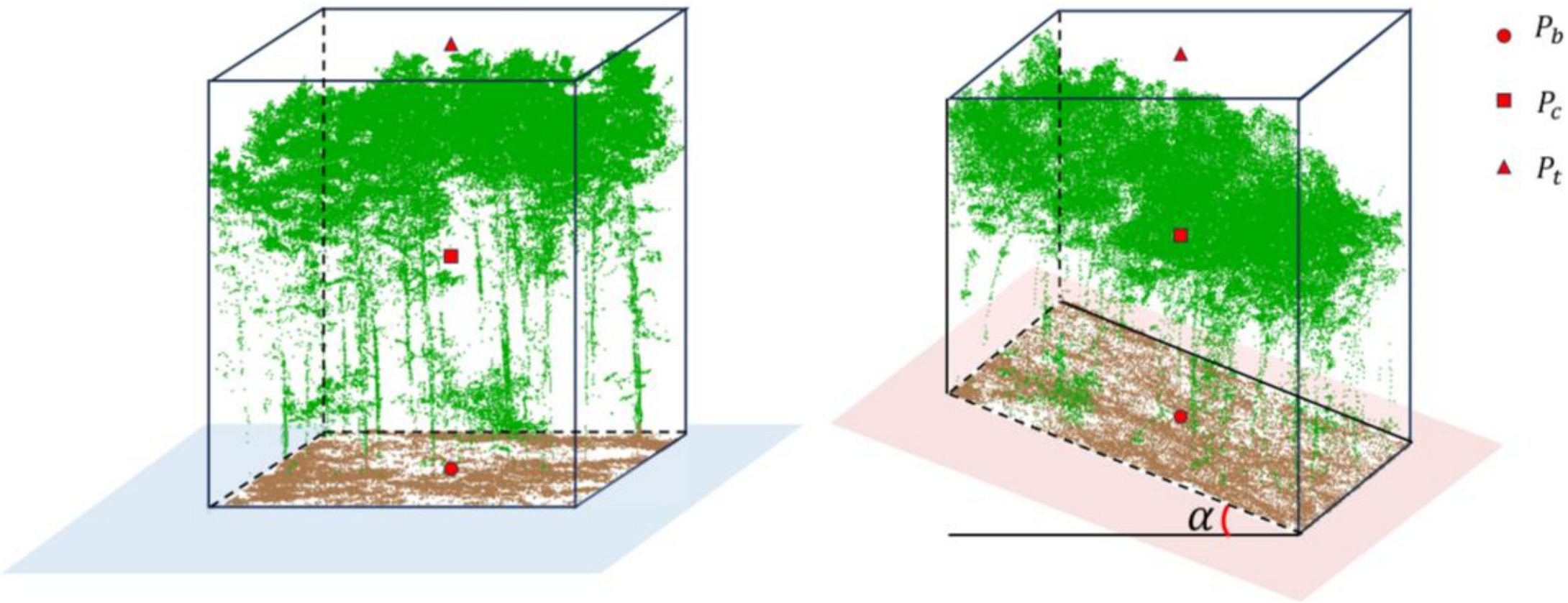

(a) (b)

**Fig. 9.** Schematic illustration of terrain adaptation. (a) Flat terrain; (b) sloped terrain.

At observation point $P_b$ on sloping terrain, terrain inclination breaks the geometric symmetry of the upper hemisphere that exists in the horizontal-base model, meaning that the field of view is no longer a regular hemisphere. To accurately capture this irregular space, the entire spherical space was divided into grid cells, and the volume of the portion of each cell within the tilted plot boundary was calculated using Monte Carlo simulation. Each cell was considered valid if the estimated volume exceeded 0.01 $m^3$, thereby determining the valid angular domain (Fig. 10b). The uniform distribution state of the point cloud within the effective angular domain was simulated simultaneously and used as the benchmark reference value ($E_{KDE}(ref)$) to correct for terrain-induced bias. The angular discretization rules for the geometric center $P_c$ and the top-surface center $P_t$ remained consistent with those of the flat-terrain model, and the only required adjustment was the replacement of the lower boundary constraint with the equation of the inclined slope surface.

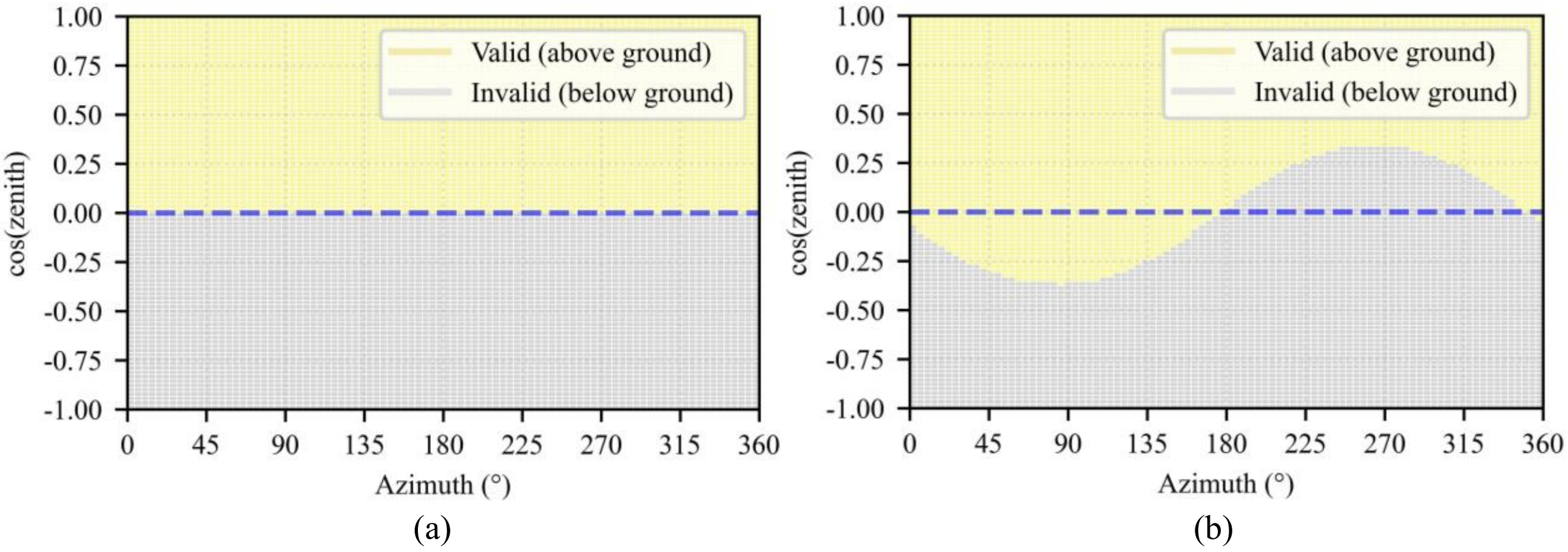

**Fig. 10.** Valid angular domains when the observation point is located at the base-surface center. (a) Flat terrain; (b) sloped terrain.

## 3.3 Boundary-aware effective domain for different sampling supports

Because DCSCI normalizes point counts by the effective volume intercepted by each angular sector, plot geometry enters the calculation only through the ray-boundary intersection function rmax(θ, φ). The same directional density, spherical KDE, and relative-entropy procedures can therefore be transferred among square, rectangular, circular, or other bounded supports by replacing the boundary function while leaving the remainder of the framework unchanged. This boundary-aware formulation prevents space outside the actual sampling support from being interpreted as a canopy gap.

For a cylindrical plot, the volume $V(A)$ associated with an arbitrary angular sector $A$ ($A=\{(\theta,\varphi)\mid\theta\in[\theta_1,\theta_2],\varphi\in[\varphi_1,\varphi_2]\}$) can be expressed in Eq. (15).

$$V(A)=\frac{1}{3}\int_{\varphi_1}^{\varphi_2}\int_{\theta_1}^{\theta_2}(\min(\frac{H}{\cos\theta},\frac{R}{\sin\theta}))^3\sin\theta d\theta d\varphi \tag{15}$$

where $R$ and $H$ denote the plot radius and height, respectively.

## 3.4 Evaluation of DCSCI performance in forest CSC characterization

### 3.4.1 Responsiveness to horizontal density and vertical stratification

Following the widely used structural interpretation that greater horizontal occupancy and vertical stratification correspond to higher canopy structural complexity (Liu et al., 2022b), we used the simulated density-stratification matrix described in Section 2.2.1 to examine the basic responsiveness of DCSCI. Canopy height, however, primarily represents the vertical scale of a stand and does not necessarily imply greater structural richness or spatial heterogeneity. We therefore used the additional simulated plots spanning contrasting canopy heights to assess whether DCSCI could distinguish variation in internal organization from variation associated with absolute vertical extent.

### 3.4.2 Discrimination of projection-equivalent arrangements

To evaluate whether the central-projection representation retained structural information that could not be recovered from fixed orthogonal projections, we used the six pairs of projection-equivalent canopy scenes described in Section 2.2.3. Within each pair, the two scenes had identical point distributions on the XY, XZ, and YZ planes but differed in their joint three-dimensional spatial configurations.

For each scene, canopy entropy (CE) was calculated following Liu et al. (2022b). Specifically, the point cloud was separately projected onto the XY, XZ, and YZ planes. A probability density function was estimated for each planar projection using kernel density estimation, and the corresponding differential entropies, $CE_{XY}$, $CE_{XZ}$, and $CE_{YZ}$, were calculated. The total CE was then obtained by integrating the three planar entropy components as a vector magnitude. CE and DCSCI values were then compared within each pair.

To determine whether the projection-equivalent scenes differed in an established canopy structural property, upward hemispherical gap fraction was calculated from the center of the plot base using voxel-based ray tracing. Gap fraction is a widely used descriptor of canopy openness and directional transmission through vegetation (Danson et al., 2007; Ramirez et al., 2013) and can be estimated from voxelized point-cloud models using ray tracing (Cifuentes et al., 2014). A ray was classified as a gap when it exited the canopy domain without intersecting an occupied voxel, and gap fraction was calculated as the proportion of gap rays over the sampled hemisphere.

### 3.4.3 Assessment of rotational invariance

The rotational stability of the proposed DCSCI was assessed by examining whether its values remain stable when plots are rotated about the vertical axis. Its performance was then compared with that of CE, an existing CSC metric based on fixed Cartesian projection planes.

To avoid sampling bias caused by changes in point cloud composition near plot boundaries during the rotation of square plots, circular plots with central symmetry were used for testing. The plot diameter was set to 25m, consistent with the GEDI ground footprint size, to enhance the practical relevance to footprint-scale laser observations. A total of 59 circular plots were clipped from the S01 and S02 study areas and used for the rotation test. The main rotation test was conducted on these field-measured plots. Three artificial forest plots were additionally included as representative cases with regular, directionally aligned canopy patterns (Fig. 11), allowing the rotational behavior of projection-based indices to be visualized more clearly.

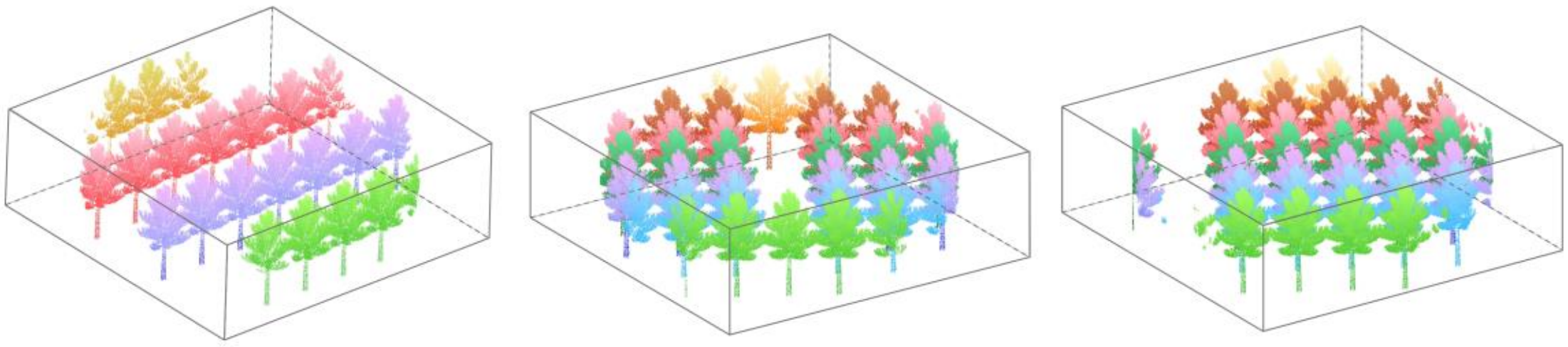

(a) (b) (c)

**Fig. 11.** Simulated circular plots of artificial forest. (a-c) Forest plots with IDs 60, 61, and 62, respectively.

Each field and simulated plot was rotated about the vertical axis passing through its geometric center and perpendicular to the XY plane. Rotation angles were set to 0°, 20°, 40°, 60°, and 80°. The CSC indices were recalculated after each rotation. For each plot, the maximum ($X_{max}$), minimum ($X_{min}$), and mean ($\bar{X}$) values of the index ($X$) across five rotation angles were calculated. The rotational range ($\Delta_{rot}(X)$) and relative range ($RR(X)$) of each plot were then derived according to Eq. (16). The minimum and maximum values of these statistics across all plots were then summarized.

$$\begin{cases} \Delta_{rot}(X) = X_{max} - X_{min} \\ RR(X) = \Delta_{rot}(X) / \overline{X} \end{cases} \tag{16}$$

## 3.5 Relationships between DCSCI and existing CSC indices

For the 1,037 field-acquired LiDAR plots, three widely used CSC indices were selected for comparative analysis: canopy cover, fractal dimension, and canopy entropy. Canopy cover is defined as the percentage of an area occupied by the vertical projection of tree crowns (Ma et al., 2017). Specifically, we employed a 0.5m resolution horizontal grid and calculated the ratio of grid cells containing point cloud data above a height threshold of 2.0m to the total number of cells within the plot. Fractal dimension (FD) was calculated using the voxel-counting (VC) regression method as described by Guzmán Q. et al. (2020). This process involved generating 10 voxel sizes ($E$) at logarithmic intervals ranging from the maximum spatial extent of the plot to the minimum effective point spacing. At each scale, the point cloud was partitioned into axis-aligned cubic voxels to determine the number of occupied voxels, denoted as $N(E)$. To mitigate potential estimation bias arising from saturation at finer scales, the effective scaling range was identified by analyzing the local slope of the log-log relationship between $N(E)$ and $1/E$. Finally, linear regression was performed within the identified linear regime, and the resulting slope represented the estimated fractal dimension. Canopy entropy (CE) was calculated following the procedure described in Section 3.4.2.

For plots with substantial topographic variation, the canopy point cloud underwent height normalization before the calculation of FD and CE, following the approach of Guzmán Q et al. (2025). This procedure normalizes the point cloud to a horizontal reference plane by subtracting the local ground elevation from the z-coordinate of each point.

## 3.6 Parameter sensitivity analysis of DCSCI estimation

The angular resolution, defined as the size of angular bins, and the concentration parameter are two critical factors that influence KDE-based spherical entropy estimation, which in turn affects the final DCSCI values. Representative plots were selected, and parameter sensitivity was quantitatively evaluated using a one-factor-at-a-time (OFAT) approach. The discretization parameter $N$ was used to define the angular partitioning scheme. Specifically, the azimuth angle was uniformly divided into $N$ intervals, while the zenith direction was divided according to the extent of the effective directional domain. For the entire sphere, the zenith direction was divided into $N$ intervals, resulting in $N \times N$ angular sectors. For a hemispherical domain, only half of the zenith range was involved, and the zenith direction was therefore divided into $N/2$ intervals, resulting in $(N/2) \times N$ angular sectors. For comparative testing, $N$ was set to 18, 24, 36, 45, 60, 90, 120, and 180, corresponding to azimuthal intervals of 20°, 15°, 10°, 8°, 6°, 4°, 3°, and 2°, respectively. Under a local approximation, the concentration parameter $\kappa$ is inversely proportional to the square of the planar bandwidth $h$, as denoted by the relationship $\kappa \propto h^{-2}$. This proportionality implies that a smaller value of $\kappa$ corresponds to a larger bandwidth $h$. Consequently, the smoothing effect of the kernel increases as the concentration parameter decreases. The concentration parameter $\kappa$ was assigned values of 30, 50, 100, 200, 300, 400, 500, 600, 700, 800, 900 and 1000 to examine the resulting changes in spherical probability density distributions, thereby enabling an assessment of the sensitivity of DCSCI to smoothing intensity.

# 4. Results

## 4.1 Potential of DCSCI in forest CSC characterization

### 4.1.1 Responsiveness to density and vertical stratification

DCSCI was calculated for nine simulated plots with identical maximum canopy height (Fig. 12). Within each vertical-layering scenario, DCSCI rose with tree density within the plot. Shifting from a single-layer to a three-layer canopy increased DCSCI substantially. These patterns demonstrate the expected response of DCSCI as a CSC index: under constant maximum height, its value increases with both horizontal density and vertical stratification.

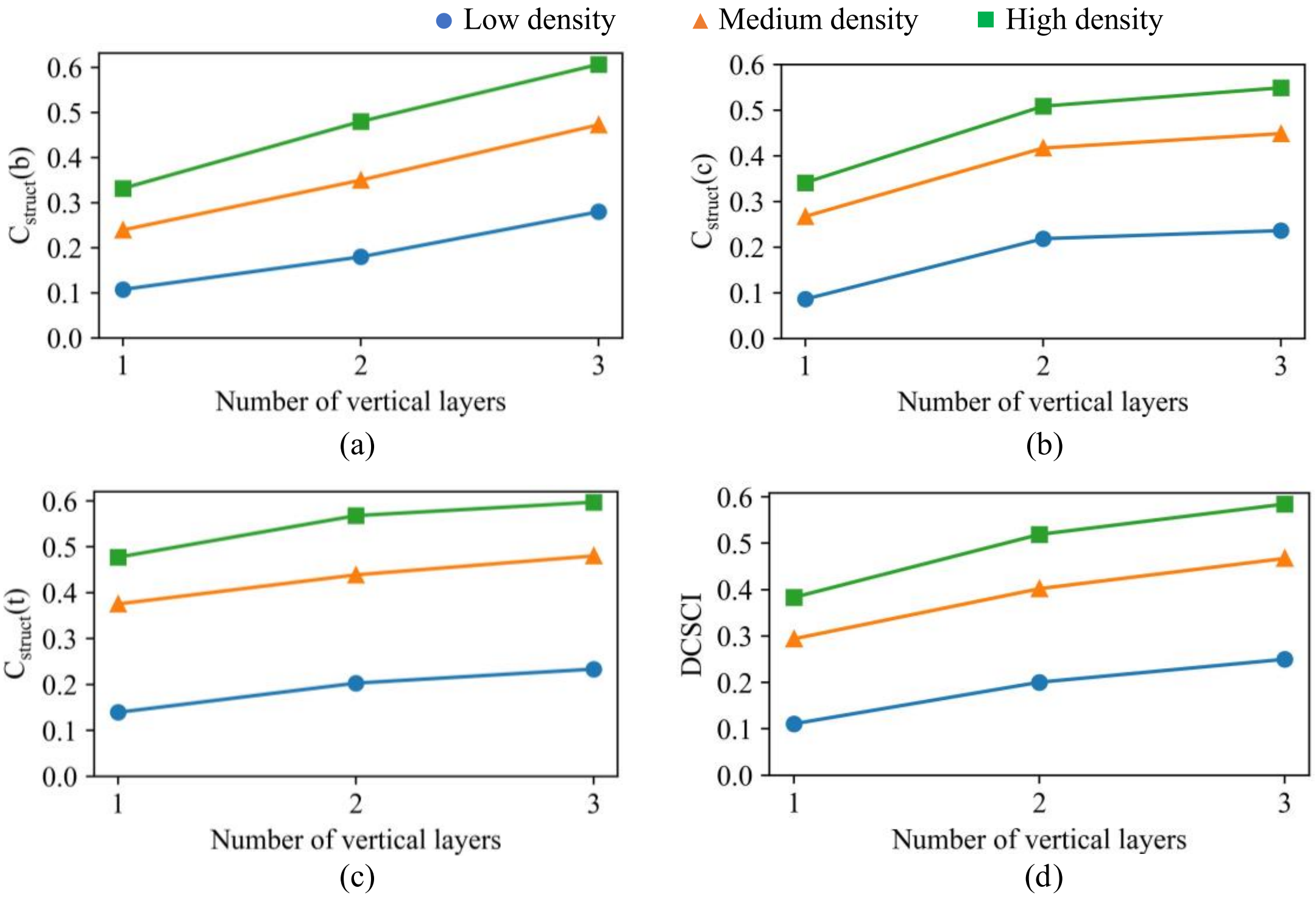

**Fig. 12.** DCSCI estimates for simulated plots with a constant maximum canopy height. (a-c) Estimates derived from observation points at the base-surface center, the geometric center, and the top-surface center, respectively; (d) final DCSCI estimates.

We further tested whether DCSCI could reduce height-related confounding and better capture structural heterogeneity using three groups of simulated plots with contrasting canopy heights (A-C). Although plot A-1 had a lower maximum canopy height, it contained three distinct vertical layers and was more strongly stratified than A-2 and A-3, both of which had simpler two-layer configurations. Reflecting this greater vertical stratification, A-1 yielded a higher DCSCI score than A-2 and A-3 (Table 2). Groups B and C represented low- and high-density stands, respectively, and used realistic tree models to better approximate the heterogeneity of natural forests. In contrast to the taller trees in plots B-1 and C-1, which formed a single-layer structure, plots B-2 and C-2 exhibited a clear two-layer vertical stratification despite their lower tree heights. Under both low-density (Group B) and high-density (Group C) conditions, DCSCI assigned higher complexity to the shorter but two-layer plots (B-2 and C-2) than to the taller single-layer plots (B-1 and C-1). Taken together, the simulations indicate that DCSCI is less confounded by absolute stand height and remains sensitive to internal canopy hierarchy.

Table 2. DCSCI results for simulated plots with different canopy heights.

| Plot | Canopy height (m) | Number of vertical layers | DCSCI |
|---|---|---|---|
| A-1 | 14.67 | 3 | 0.900 |
| A-2 | 21.58 | 2 | 0.839 |
| A-3 | 26.70 | 2 | 0.830 |
| B-1 | 25.0 | 1 | 0.124 |
| B-2 | 13.0 | 2 | 0.179 |
| C-1 | 25.0 | 1 | 0.435 |
| C-2 | 13.0 | 2 | 0.733 |

### 4.1.2 Discrimination of projection-equivalent 3D arrangements

The projection-equivalent scenes had identical point distributions on the XY, XZ, and YZ planes but different 3D arrangements. Using the PE1 pair as a representative example, PE1-A and PE1-B shared the same planar probability density distributions on all three orthogonal planes (Figs. 13c-e), whereas their spherical directional probability density distributions differed across the three observation viewpoints (Figs. 13f-k).

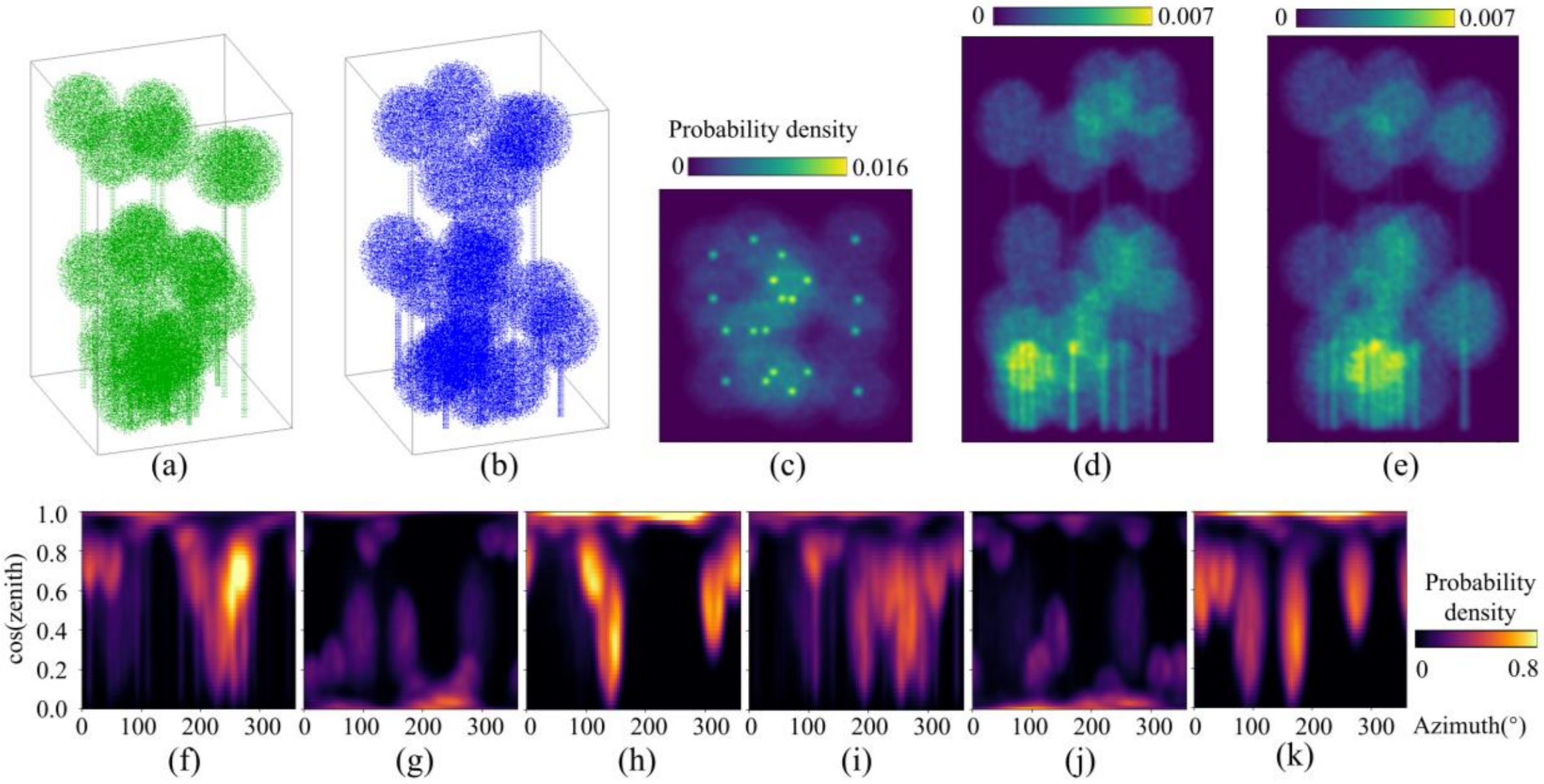

**Fig. 13.** Planar probability densities and spherical directional probability densities for a representative projection-equivalent canopy pair. (a, b) Point clouds of PE1-A and PE1-B; (c-e) their identical probability density distributions projected onto the XY, XZ, and YZ planes, respectively; (f-h) normalized spherical probability densities of PE1-A estimated by vMF-KDE from the bottom, center, and top observation points, respectively; (i-k) corresponding spherical KDE results for PE1-B.

Across all six pairs, the identical planar probability density distributions resulted in identical $CE_{XY}$, $CE_{XZ}$, $CE_{YZ}$, and total CE values within each pair. By contrast, the viewpoint-specific DCSCI components and the final DCSCI values differed between the two scenes in every pair (Table 3).

Table 3. CE, DCSCI, and upward hemispherical gap fraction of projection-equivalent canopy scene pairs.

| Plot | $CE_{XY}$ | $CE_{XZ}$ | $CE_{YZ}$ | CE | $C_{struct}(b)$ | $C_{struct}(c)$ | $C_{struct}(t)$ | DCSCI | Gap fraction |
|---|---|---|---|---|---|---|---|---|---|
| PE1-A | 5.590 | 6.042 | 6.063 | 10.223 | 0.592 | 0.546 | 0.403 | 0.514 | 0.332 |
| PE1-B | 5.590 | 6.042 | 6.063 | 10.223 | 0.673 | 0.608 | 0.530 | 0.604 | 0.293 |
| PE2-A | 5.628 | 5.963 | 5.925 | 10.116 | 0.510 | 0.556 | 0.468 | 0.511 | 0.488 |
| PE2-B | 5.628 | 5.963 | 5.925 | 10.116 | 0.624 | 0.588 | 0.489 | 0.567 | 0.413 |
| PE3-A | 5.536 | 5.869 | 5.865 | 9.974 | 0.425 | 0.622 | 0.574 | 0.541 | 0.586 |
| PE3-B | 5.536 | 5.869 | 5.865 | 9.974 | 0.386 | 0.546 | 0.490 | 0.474 | 0.649 |
| PE4-A | 5.474 | 5.727 | 5.731 | 9.778 | 0.397 | 0.375 | 0.365 | 0.379 | 0.590 |
| PE4-B | 5.474 | 5.727 | 5.731 | 9.778 | 0.490 | 0.437 | 0.370 | 0.432 | 0.527 |
| PE5-A | 5.456 | 6.039 | 5.989 | 10.105 | 0.439 | 0.522 | 0.365 | 0.442 | 0.563 |
| PE5-B | 5.456 | 6.039 | 5.989 | 10.105 | 0.460 | 0.557 | 0.467 | 0.494 | 0.552 |
| PE6-A | 5.484 | 5.887 | 5.849 | 9.947 | 0.551 | 0.463 | 0.474 | 0.496 | 0.502 |
| PE6-B | 5.484 | 5.887 | 5.849 | 9.947 | 0.590 | 0.498 | 0.573 | 0.554 | 0.385 |

Upward hemispherical gap fraction also differed within all six pairs, with absolute within-pair differences ranging from 0.011 to 0.117 (Table 3). Given that gap fraction is an established descriptor of canopy openness and directional transmission, these differences indicate that the paired scenes were not structurally identical, despite having identical distributions on the three orthogonal projection planes. DCSCI also yielded different values within each pair, whereas CE remained unchanged. Taken together, these results suggest that, for the projection-equivalent scenes examined here, the spherical directional representation retained aspects of the joint 3D arrangement that were not expressed by the three orthogonal projection entropies, allowing DCSCI to provide additional information on 3D canopy arrangement.

### 4.1.3 Stability under azimuthal rotation

Across the 59 field plots and three artificial plots, DCSCI changed only slightly under azimuthal rotation. Its absolute rotational range was $8.200 \times 10^{-6}$ to $2.477 \times 10^{-4}$ and its relative range was 0.001% to 0.040%, whereas CE showed substantially larger ranges of 0.005 to 0.567 and 0.049% to 6.758%, respectively (Table 4).

Table 4. Sensitivity comparison of the two indices under rotational perturbations.

| CSC indices | $\Delta_{rot}$ | | $RR$ | |
|---|---|---|---|---|
| | Min. | Max. | Min. | Max. |
| DCSCI | $8.200 \times 10^{-6}$ | $2.477 \times 10^{-4}$ | 0.001% | 0.040% |
| CE | 0.005 | 0.567 | 0.049% | 6.758% |

By contrast, CE varied more noticeably during rotation. Fig. 14 presents boxplots for the 10 plots with the largest CE ranges across rotation angles. CE fluctuated less in natural forests with irregular structures but was more sensitive in artificial forests with regular and directionally aligned patterns.

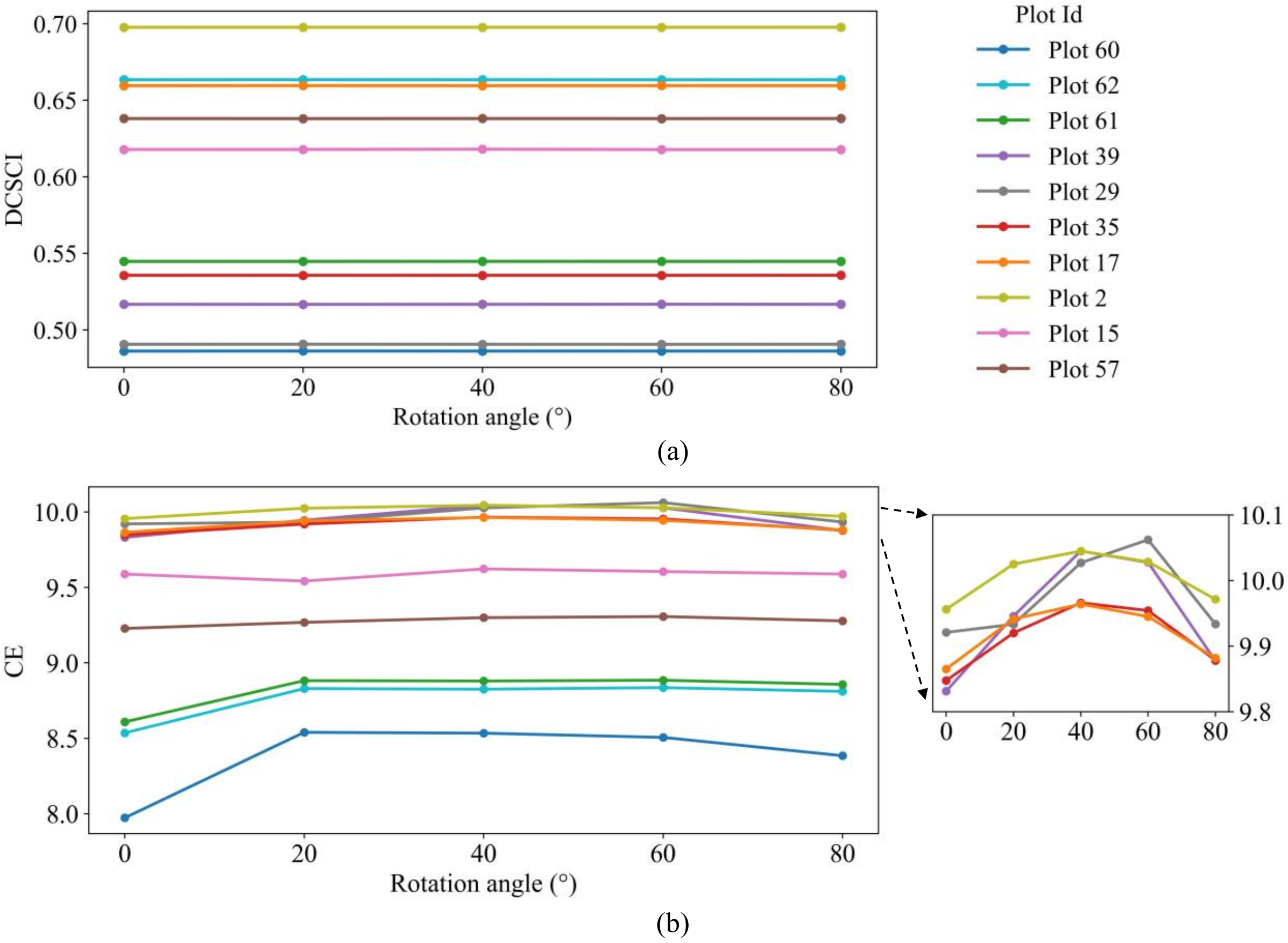

**Fig. 14.** Variations in index values during plot rotation. (a) DCSCI; (b) CE.

By representing canopy structure as a directional probability density distribution on the sphere, DCSCI reduces the dependence of structural complexity estimates on coordinate system orientation, thereby mitigating systematic variation induced by azimuthal rotation. This orientation stability improves the correspondence in the mapping between physical canopy structure and numerical values, providing more stable candidate labels for developing footprint-scale CSC products.

## 4.2 Comparison with existing CSC indices

### 4.2.1 Comparison with canopy cover

DCSCI increased with canopy cover across the field-acquired plots, and the two indices showed a significant positive relationship ($R^2 = 0.50$; Fig. 15). Plots with higher canopy cover generally had higher DCSCI values. However, DCSCI spanned a wide range of values when canopy cover approached 1, pointing to saturation of canopy cover under high-cover conditions.

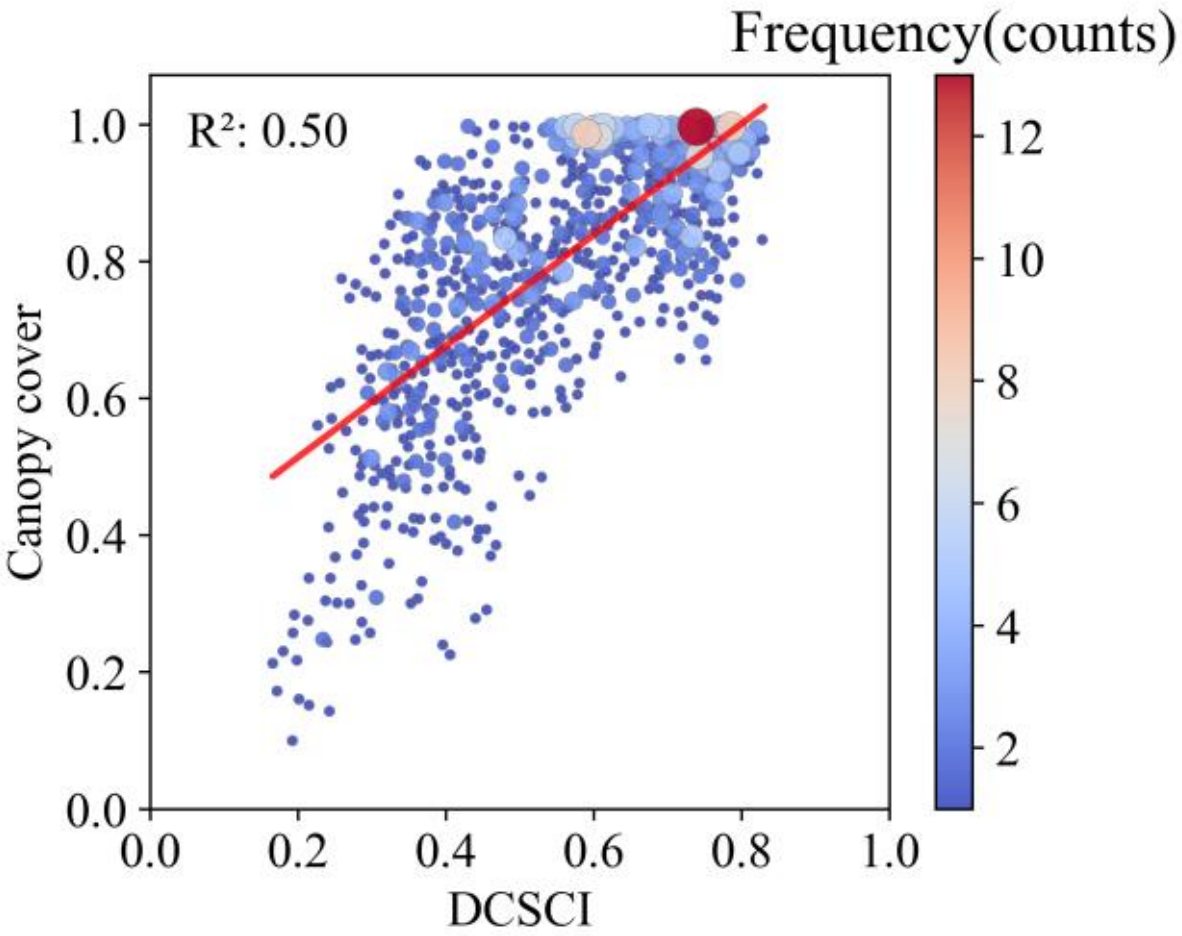

**Fig. 15.** Scatter plot between DCSCI and canopy cover.

This saturation effect is evident in four representative plots from study area S06 shown in Fig. 16. Although canopy cover was uniformly 1.0 in all four plots, their XZ and YZ projections captured substantial differences in 3D occupancy. Plot (a) had the sparsest vertical occupancy, followed by plot (b), whereas plots (c) and (d) exhibited progressively more filled canopy volumes. In parallel with this increase in volumetric occupancy, DCSCI rose from 0.465 and 0.491 in plots (a) and (b) to 0.647 and 0.707 in plots (c) and (d), respectively. Once horizontal filling approaches saturation, canopy cover no longer resolves additional variation in vertical occupancy or volumetric filling. As an index primarily quantifying horizontal filling, canopy cover is insufficient to fully represent canopy structural complexity.

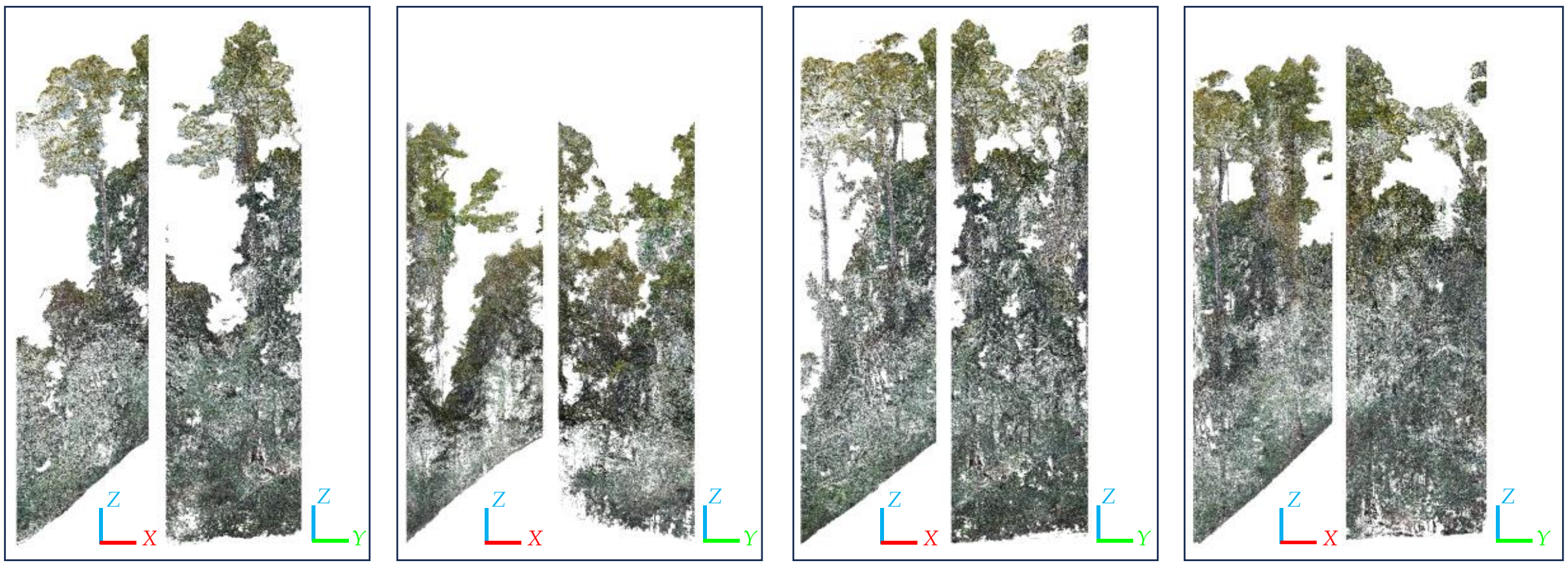

(a) (b) (c) (d)

**Fig. 16.** Four representative plots from study area S06.

### 4.2.2 Comparison with canopy entropy

Across all 1,037 field plots, DCSCI showed only a weak positive relationship with canopy entropy (CE), with an $R^2$ of 0.14 (Fig. 17a). The scatter plot did not exhibit a clear overall trend when plots from all study areas were pooled.

The height distributions varied markedly among the ten study areas (Fig. 17b). Several sites, including S01-S05, S07, and S10, were mainly concentrated within a relatively narrow height range of approximately 20-30 m, whereas S08 and S09 covered broader height ranges. In contrast, S06 was dominated by taller plots. These contrasting distributions indicate that the pooled comparison included plots with substantially different vertical extents. However, because the study areas also differed in species composition and forest type, the pooled analysis alone could not determine whether the weak DCSCI-CE relationship was mainly associated with height range differences or broader differences among sites.

To further examine this issue, we repeated the DCSCI-CE correlation analysis using only plots with canopy heights between 20 and 30m across all sites. Within this height constrained subset, the relationship between DCSCI and CE became substantially stronger, with an $R^2$ of 0.80 (Fig. 17c). This result indicates that, when plots were compared within a similar height range, the two indices showed a much closer correspondence in characterizing canopy structural variation.

We then conducted an additional analysis within S09, where plot heights covered a broad range while site conditions and species composition were more comparable than in the pooled dataset. When all S09 plots were analyzed together, the relationship between DCSCI and CE remained moderate, with an $R^2$ of 0.32 (Fig. 17d). After the S09 plots were stratified into height intervals, however, the DCSCI-CE relationships became much stronger within most height constrained groups. The $R^2$ values were 0.64 for the 20-30 m interval, 0.72 for the 30-40 m interval, 0.80 for the 40-50 m interval, 0.73 for the 50-60 m interval, and 0.78 for the 60-70 m interval. This pattern suggests that the weakened DCSCI-CE relationship in the pooled analysis was not solely caused by differences among study areas. Instead, the correspondence between the two indices increased when comparisons were made among plots with similar height ranges.

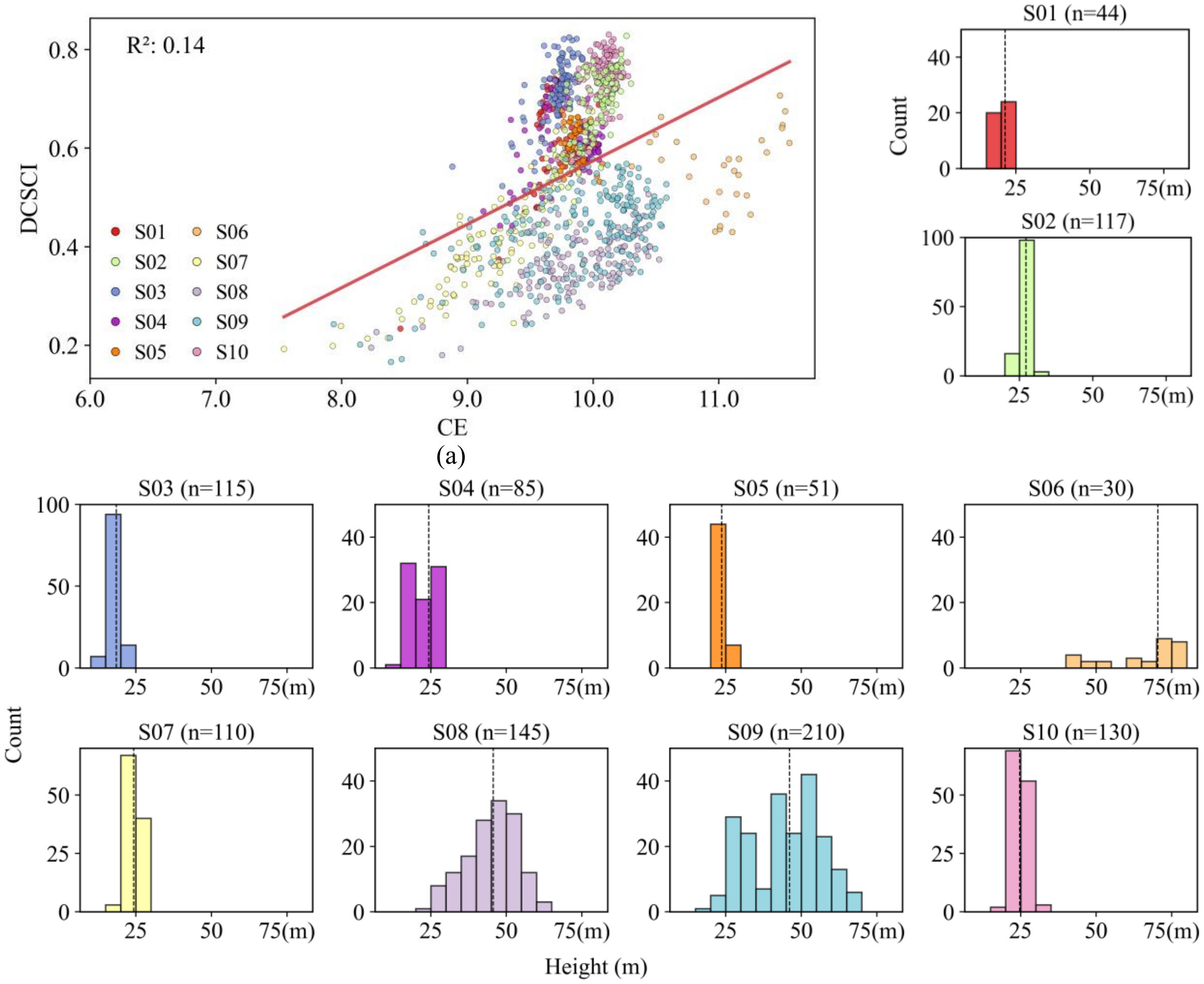

(b)

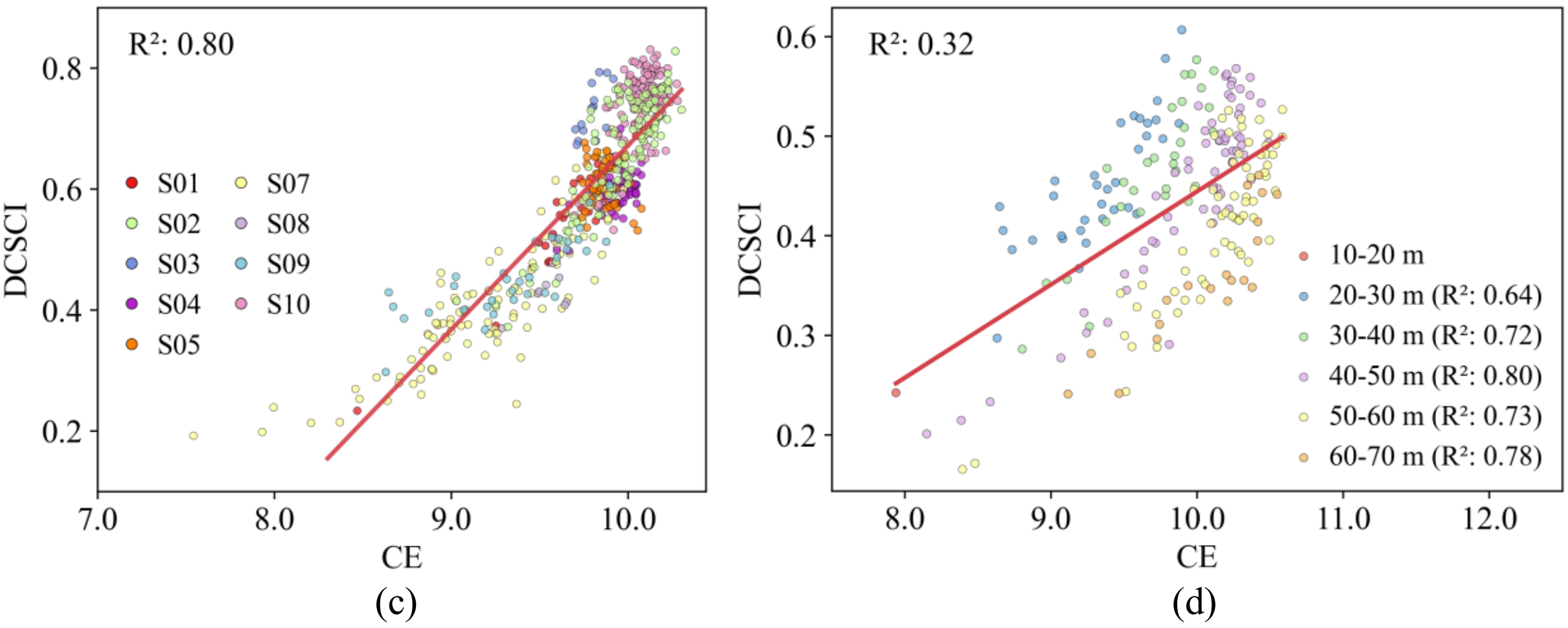

**Fig. 17.** Comparison between DCSCI and CE in field plots. (a) Relationship between DCSCI and CE across all field plots; (b) height distributions of plots in ten study areas; (c) relationship between DCSCI and CE for plots with canopy heights between 20 and 30m; (d) height-stratified relationship between DCSCI and CE in S09.

Together, these field results suggest that CE and DCSCI can show strong correspondence when canopy height range is constrained, whereas their relationship becomes weaker when plots with substantially different vertical scales are combined. These observations raised the possibility that differences in absolute canopy height may contribute to the weak pooled relationship between CE and DCSCI. We further evaluated this possibility using the three groups of simulated plots with contrasting canopy heights described in Section 2.2.2.

Fig. 18 compares the resulting CE and DCSCI estimates. In group A, A-1 had a lower absolute canopy height but exhibited a distinct three-layer vertical structure formed by the staggered arrangement of canopy elements. By contrast, A-2 and A-3 had greater absolute heights but simpler two-layer vertical configurations. A-1 showed lower CE than A-2 and A-3, whereas DCSCI followed the opposite pattern. In group B, B-1 consisted of a single-layer canopy extending over a larger vertical range, while B-2 was composed of shorter tree models but displayed a clear two-layer vertical structure. CE was higher in B-1 than in B-2, while DCSCI exhibited the reverse ranking. Compared with group B, group C had greater horizontal density, while the overall trends of CE and DCSCI remained consistent with those observed in group B. The divergent behavior of the two indices indicates that CE incorporates absolute vertical extent as part of its entropy-based description of 3D canopy occupation, whereas DCSCI better preserved differences associated with relative vertical stratification and internal canopy organization after reducing height-related scale effects.

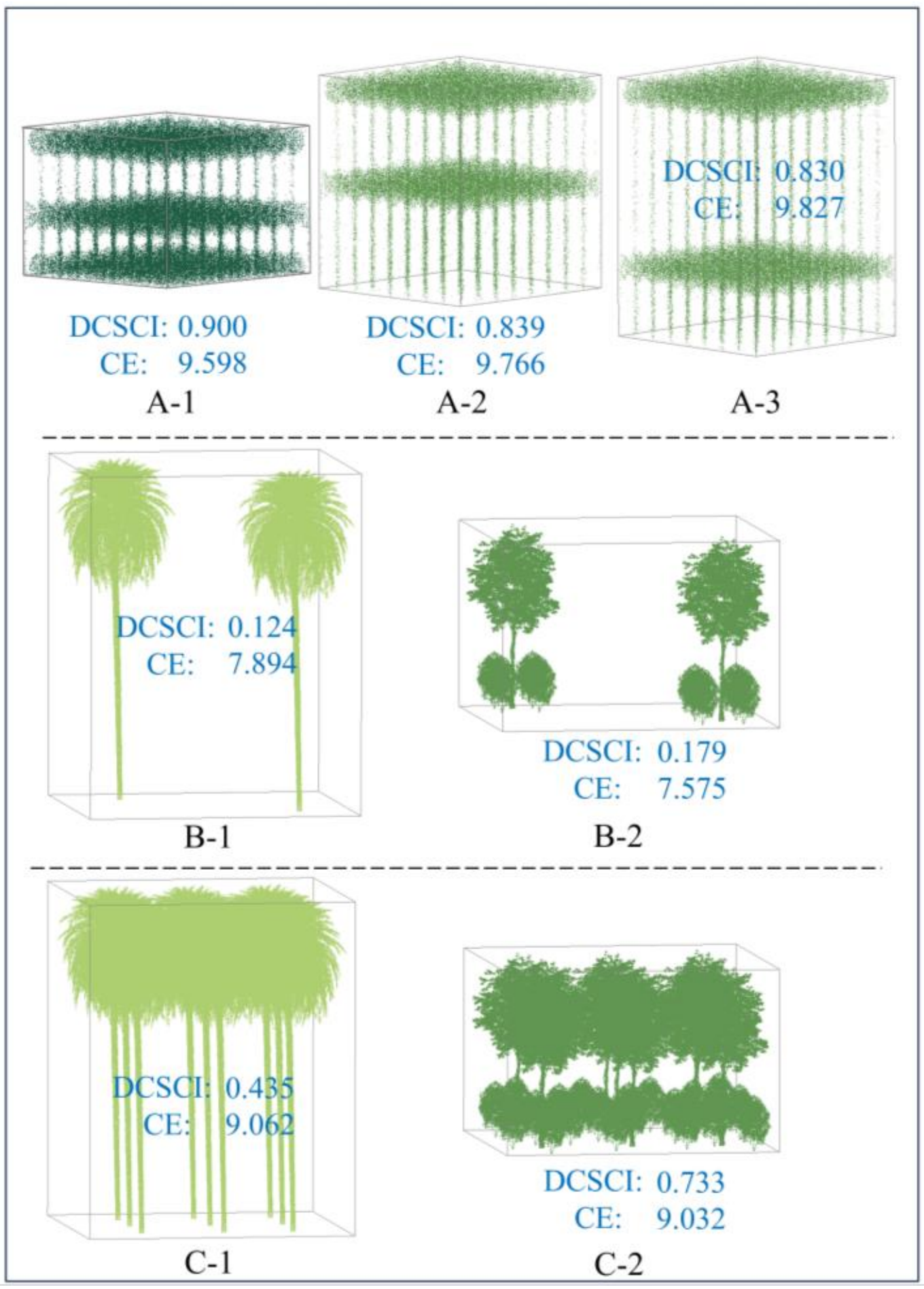

(a)

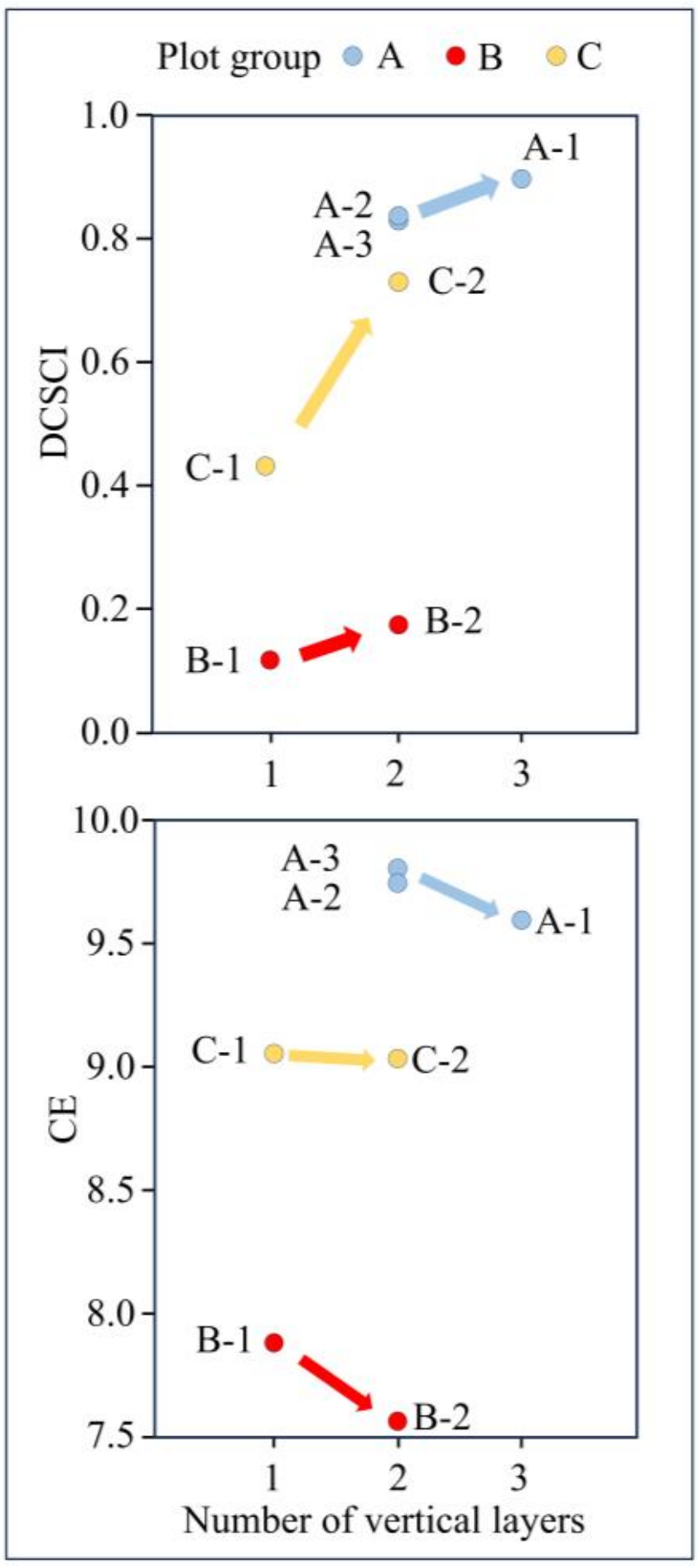

(b)

**Fig. 18.** Comparison of DCSCI and CE in simulated plots with contrasting canopy heights. (a) DCSCI and CE estimates for the simulated plots; (b) trends in DCSCI and CE across groups A, B, and C.

### 4.2.3 Comparison with fractal dimension

DCSCI was positively related to fractal dimension (FD) across all plots ($R^2 = 0.64$; Fig. 19a). Because FD derived from axis aligned box counting is calculated within a regular Euclidean grid, height normalization is commonly applied before box counting to reduce the influence of terrain. To examine whether terrain conditions affected the agreement between DCSCI and FD, plots with slopes less than 5° were considered flat terrain. For these 313 flat plots, the relationship between DCSCI and FD remained strong, with an $R^2$ of 0.65 (Fig. 19b).

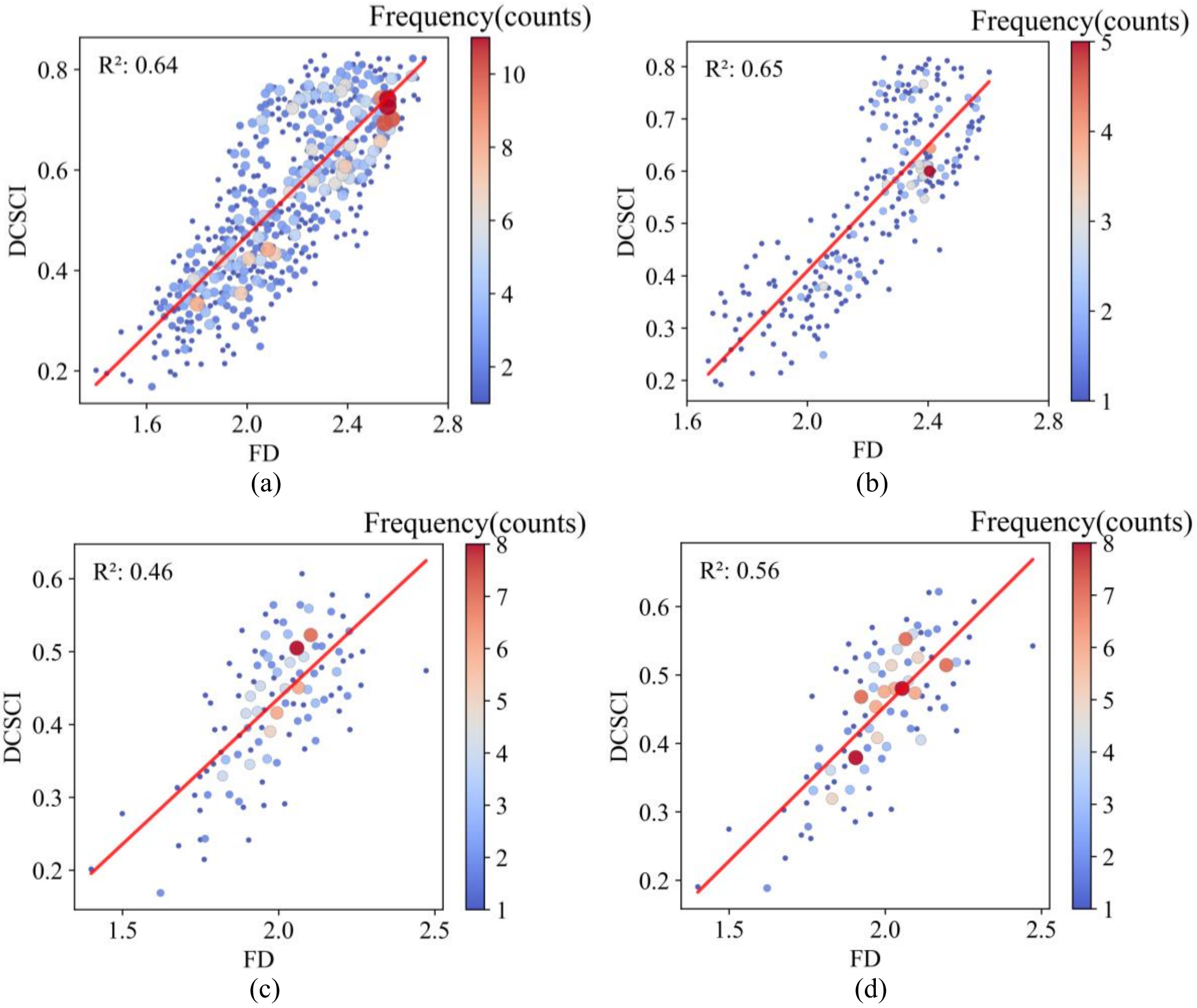

**Fig. 19.** Relationships between DCSCI and FD under different terrain and preprocessing conditions. (a) All plots; (b) flat plots with slopes less than 5°; (c) S09 plots using original point clouds for DCSCI; and (d) S09 plots using height normalized point clouds for DCSCI.

S09 was then selected as an example of complex terrain because its plot slopes ranged from 7.3° to 55.6°, with a mean of 30.6° and a median of 33.7°. In this site, the relationship between DCSCI and FD decreased to $R^2 = 0.46$ when FD was calculated from height normalized point clouds and DCSCI was calculated from the original point clouds using the terrain adaptive domain (Fig. 19c). When DCSCI was recalculated from the same height normalized point clouds, the relationship increased to $R^2 = 0.56$ (Fig. 19d). This change indicates that the relationship between DCSCI and FD was affected by the geometric transformation introduced by height normalization.

Height normalization transforms canopy points from the original terrain following space into a vertically adjusted coordinate space. This operation can alter the spatial adjacency among canopy elements, modify gap configurations, and change the apparent vertical arrangement of points on sloped terrain. The increase in the DCSCI and FD relationship after recalculating DCSCI from height normalized point clouds therefore indicates that height normalization affected the structural information represented by the point cloud and consequently changed the relationship between the two indices. By avoiding this transformation, DCSCI preserves the original spatial topology of canopy elements and characterizes canopy structure within a terrain adaptive spatial domain.

## 4.3 Effect of angular resolution and concentration parameter on DCSCI

## estimation

### 4.3.1 Angular binning

We selected 24 plots spanning a broad range of DCSCI values from S01 to assess sensitivity to angular resolution. Comparative tests were conducted by varying the angular discretization parameter $N$, which was set to 18, 24, 36, 45, 60, 90, 120, and 180. As shown in Fig. 20a, DCSCI changed in stages as $N$ increased. Across all plots, DCSCI was highest at the coarsest angular resolution, $N = 18$. Increasing $N$ to 24 and 36 led to a marked decline in DCSCI. Further grid refinement produced progressively smaller changes, and DCSCI gradually stabilized.

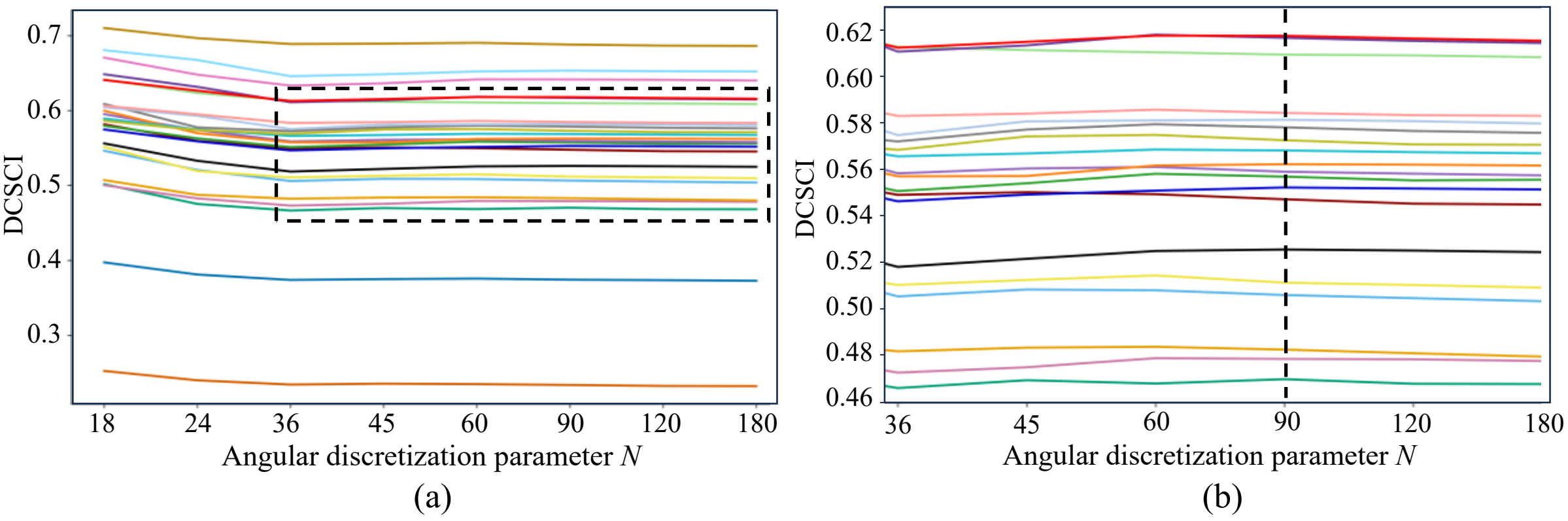

**Fig. 20.** Sensitivity of DCSCI estimation to angular binning. (a) DCSCI estimates under different angular discretization parameters; (b) enlarged view of the rectangular region in (a).

At coarse angular resolution, each cell encompassed a large spatial volume, causing canopy elements and gaps to be aggregated within the same statistical unit. This aggregation blurred structural features that would otherwise be separated at finer resolutions, thereby smoothing inter-cell differences and masking internal canopy heterogeneity. As a result, the probability distribution of the point cloud became artificially homogenized. As $N$ increased, the angular volume of each grid cell decreased, allowing canopy clustering and void structure to emerge more clearly. Under finer angular partitioning, the dispersion of the probability distribution increased and DCSCI decreased, gradually approaching a more resolved representation of canopy structure.

Although DCSCI estimates began to plateau once $N$ exceeded 36, the remaining variations still affected inter-plot rankings (Fig. 20b). At $N = 90$, both DCSCI values of individual plots and their rankings had largely stabilized. Beyond this threshold, further grid refinement no longer substantially changed the inter-plot rankings while increasing computational cost. We therefore used $N = 90$ as an operational compromise between structural discrimination and computational efficiency.

### 4.3.2 Concentration parameter

In spherical kernel density estimation, the concentration parameter $\kappa$ controls the kernel bandwidth and therefore the smoothness of the directional probability density. We evaluated sensitivity to $\kappa$ by varying it from 30 to 1000 (Fig. 21). Smaller $\kappa$ values oversmoothed the distribution, producing overly diffuse directional densities. Conversely, excessively large $\kappa$ values undersmoothed the distribution, producing sharp local peaks that may reflect overfitting and numerical instability.

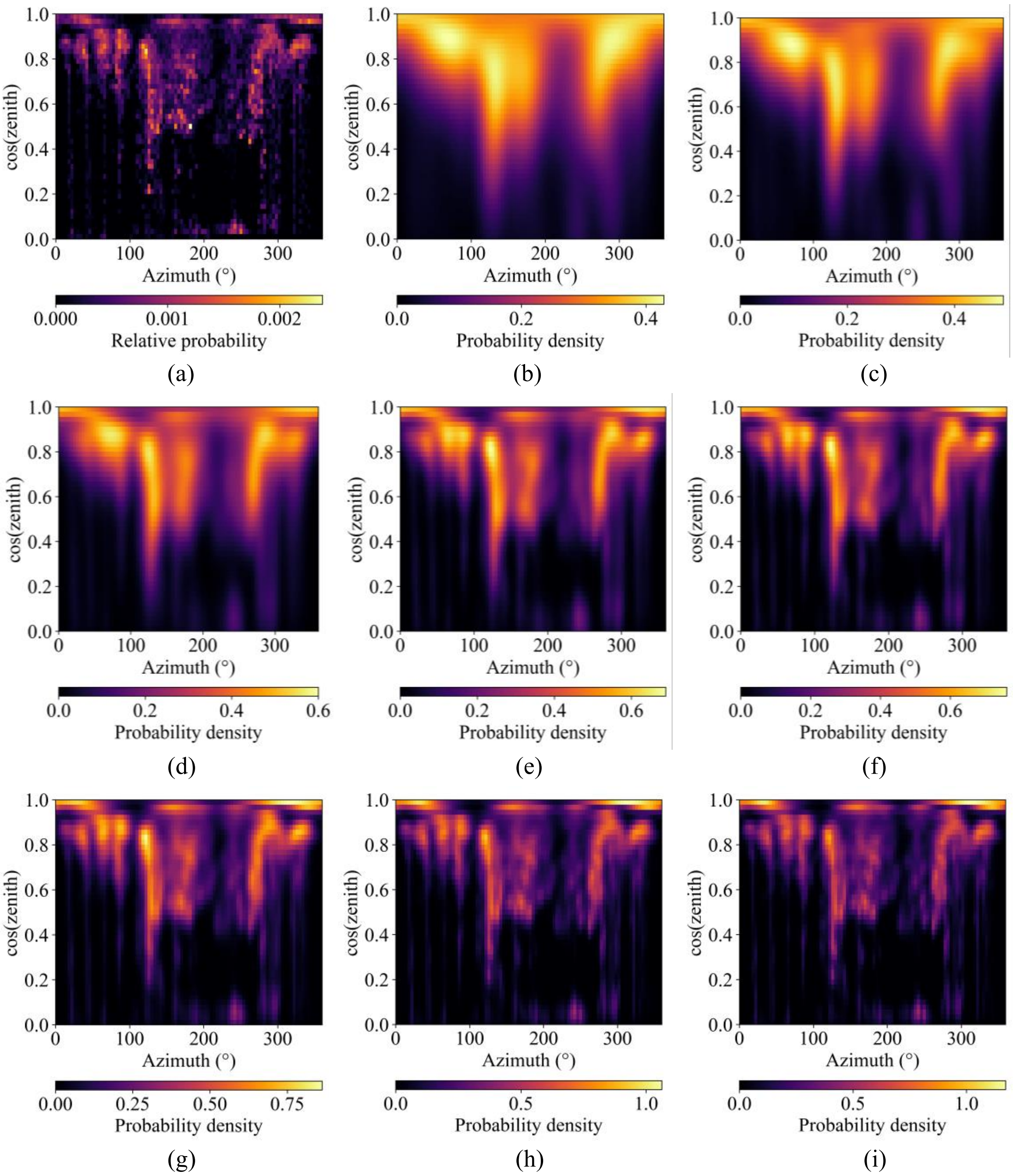

**Fig. 21.** Effect of concentration parameter $\kappa$ on directional probability density distributions. (a) Relative probability distribution over discrete grids; (b-i) spherical KDE results with $\kappa$ = 30, 50, 100, 200, 300, 500, 800, and 1000, respectively.

Using the representative plots described in Section 4.3.1, we further quantified how $\kappa$ affected spherical entropy estimates. Quantitative results from the base-surface center viewpoint are shown in Fig. 22. Entropy decreased as $\kappa$ increased, with a clear inflection point at $\kappa = 200$. Values below this threshold primarily captured broad angular patterns, whereas larger values increasingly fitted local point density variation. To improve the ability to distinguish fine canopy structural features while maintaining numerical robustness, $\kappa$ was ultimately set to 300 in this study.

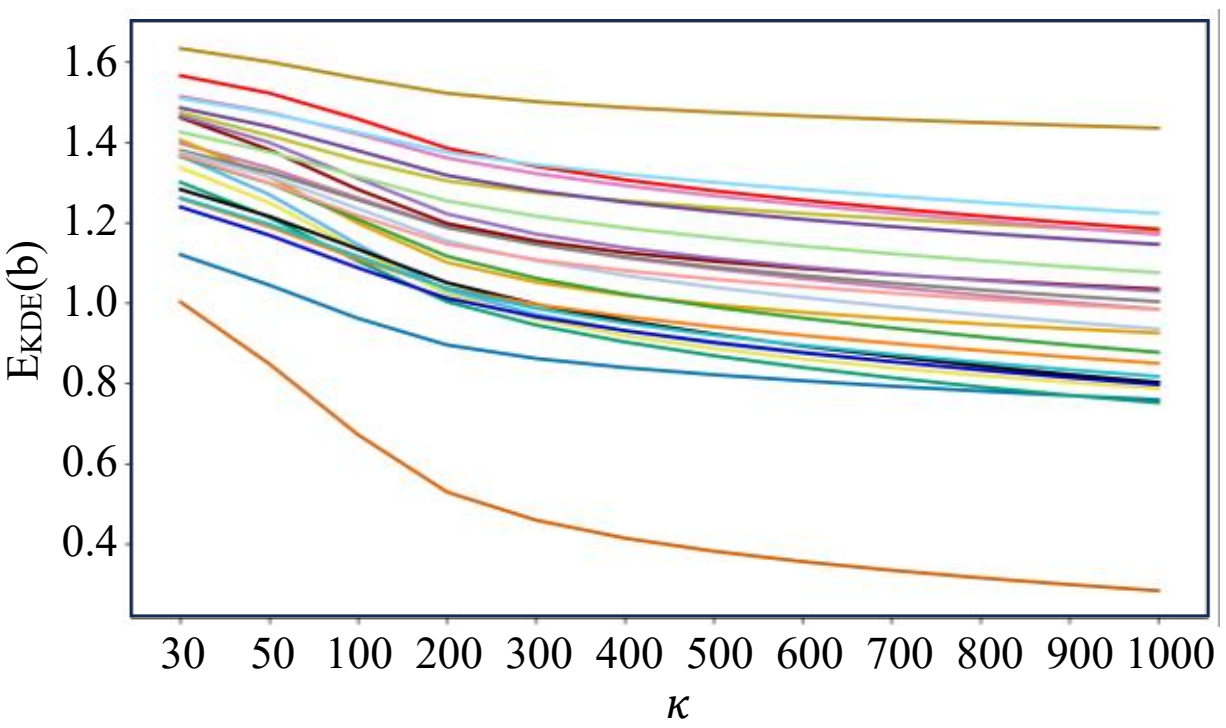

**Fig. 22.** Effect of concentration parameter $\kappa$ on entropy estimation.

Fig. 23 summarizes DCSCI estimates across $\kappa$ values. DCSCI decreased markedly with increasing $\kappa$. For plots with clearly distinct DCSCI values, relative rankings remained stable across $\kappa$ values. In contrast, plots with similar DCSCI values exhibited minor local rank shifts. Overall, $\kappa$ affected absolute DCSCI magnitudes but had limited influence on the index’s discriminatory capacity, except for minor rank reversals among plots with very similar values.

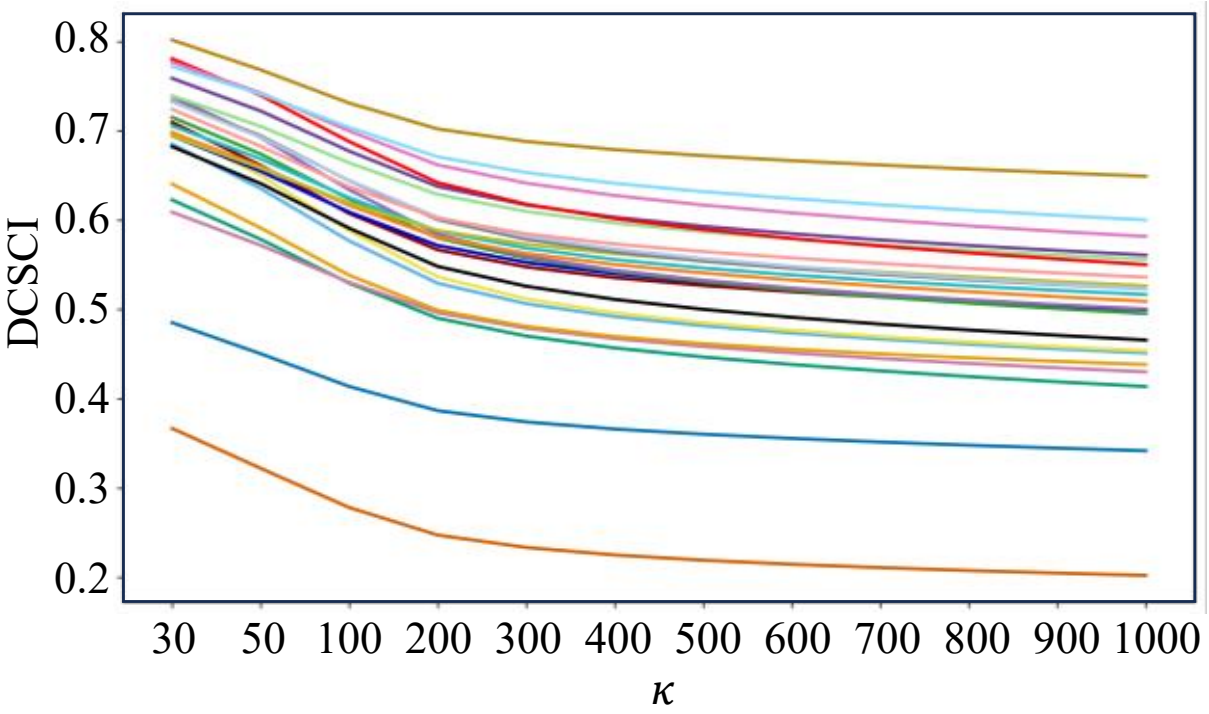

**Fig. 23**. Sensitivity of DCSCI estimation to concentration parameter $\kappa$.

# 5. Discussion

DCSCI adapts a spherical directional representation to characterize canopy structural complexity. Rather than relying only on a small set of fixed Cartesian projections, it summarizes canopy organization as directional probability distributions on the unit sphere. Effective-volume normalization and relative entropy against a domain-specific reference are used to reduce direct dependence on spatial extent, while boundary-aware and terrain-adaptive domains accommodate different sampling supports and topographic settings. The discussion therefore focuses on directional information and orientation stability, scale comparability, and the two effective-domain extensions.

## 5.1 Directional information and rotational stability

The projection-equivalent experiment illustrates the information limitation of representing 3D canopy structure through three fixed orthogonal projections. The XY, XZ, and YZ point distributions are three planar marginals of a joint 3D configuration and do not uniquely determine the underlying spatial arrangement. Accordingly, CE, which is derived from these three projected distributions, was identical by construction within each pair.

Upward hemispherical gap fraction also differed within all six pairs, indicating that the projection-equivalent scenes were not structurally identical. The paired scenes exhibited different spherical directional probability density fields, and these differences were reflected in their DCSCI values. This result suggests that the spherical directional representation retained aspects of the joint 3D arrangement that were not expressed by the three orthogonal projection entropies, allowing DCSCI to provide additional information on their 3D directional arrangement.

The spherical directional representation also provides a basis for orientation stability. Rotating a canopy about the vertical axis shifts the azimuth assigned to its elements but does not change their relative directional filling within an azimuthally symmetric support. By contrast, CE is evaluated on fixed XZ and YZ planes, so changing the orientation of aligned structures alters point overlap and projected dispersion even when the physical canopy is unchanged.

Artificial plots 60-62 make this mechanism visible. At 60° rotation, their CE values differed from the initial orientation by as much as 0.5668, 0.2763, and 0.2999, respectively. When tree rows align with a Cartesian axis, lateral projection causes substantial point overlap, producing a concentrated KDE surface and lower entropy. Rotation disperses the same points across the XZ or YZ plane and changes CE despite an unchanged physical canopy (Fig. 24).

This issue is consequential for cross-scale use. A structural index intended to serve as a plot-level label or to be linked with footprint-scale laser observations should map the same physical canopy to a unique or near-unique value regardless of arbitrary coordinate orientation. The near-invariance of DCSCI therefore strengthens the correspondence between canopy geometry and index value and reduces orientation-induced label noise.

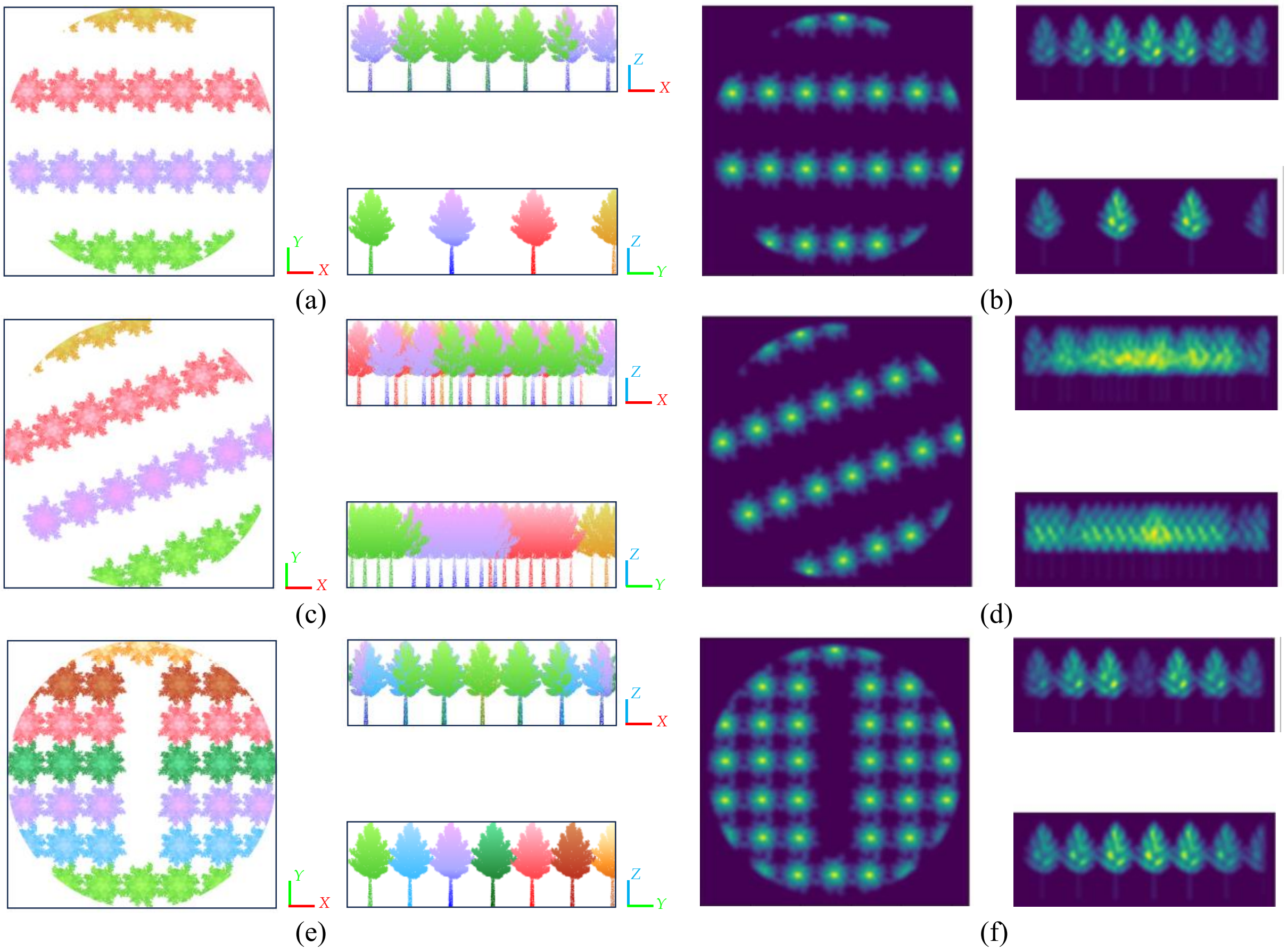

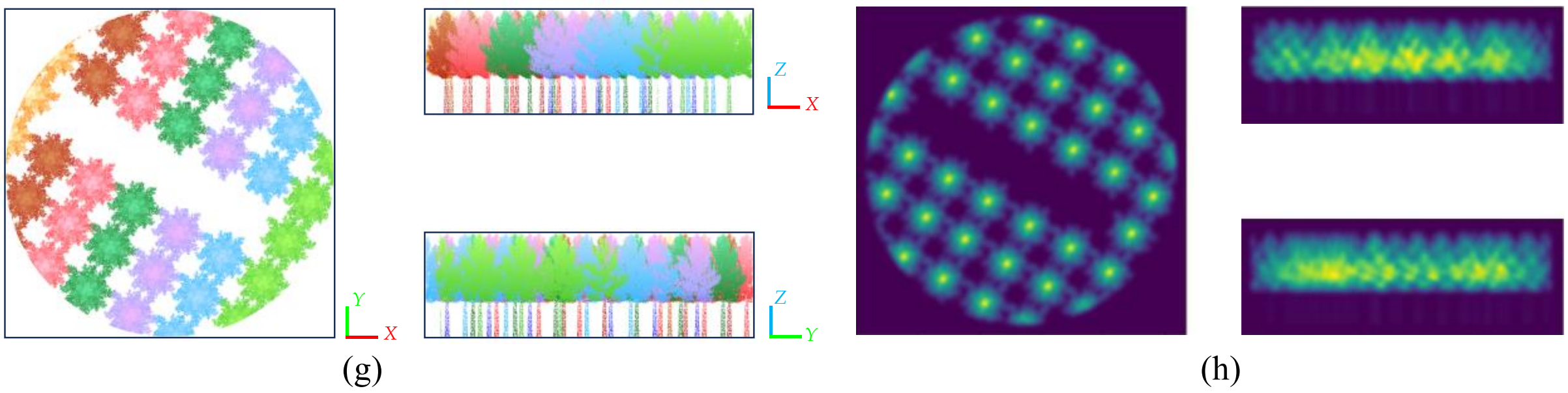

**Fig. 24.** Examples of plot rotation and the corresponding probability density distributions. (a, c, e, g) Three-view projections (XY, XZ, and YZ) of Fig. 11a, Fig. 11a rotated by 20°, Fig. 11b, and Fig. 11b rotated by 60°, respectively; (b, d, f, h) corresponding probability density distributions.

## 5.2 Scale effects and structural decoupling

The results in Section 4.2.2 indicate that variations in CE are partly confounded with absolute canopy height when CE is used to characterize internal canopy organization. This sensitivity is not incidental; rather, it follows from the scale transformation property of differential entropy (Thomas and Joy, 2006). When the spatial variable $X$ is scaled by a factor $\alpha$ (i.e., $Y = \alpha X$), the differential entropy transforms as follows:

$$E(Y) = E(X) + \ln(|\alpha|) \tag{17}$$

Specifically, when the relative spatial configuration remains unchanged, expanding the vertical domain, such as the canopy height range, will increase differential entropy under a comparable relative configuration. Therefore, CE naturally contains information on the absolute size of the occupied 3D canopy space, together with information on internal canopy arrangement. This property is meaningful when the objective is to describe absolute 3D canopy occupation. However, because canopy height is already an independent and well-defined structural attribute, coupling between CE and height may complicate its interpretation when CE is used to compare relative internal organization among stands with contrasting heights, forest types, or growth forms.

This scale dependence is not limited to the vertical dimension. The same principle also applies to horizontal support. For example, if an identical stand pattern is replicated horizontally to form a 2 × 2 arrangement, the local canopy organization within each replicated unit remains unchanged, but the spatial domain occupied by the projected point distribution becomes larger. In this case, the entropy of the horizontal projection increases with the enlarged horizontal support, while the lateral projections are also affected because their horizontal coordinate ranges expand. Thus, an entropy-based descriptor may increase even when the canopy pattern is repeated rather than structurally enriched at the local scale. This behavior again reflects the fact that CE encodes absolute spatial occupation as well as internal distributional heterogeneity.

By comparison, DCSCI proposed in this study reduces direct scale dependence through a volume-normalized relative entropy formulation. In the DCSCI calculation, the point cloud is transformed into a spherical coordinate system. Unlike Cartesian coordinates, where conventional cells are typically equal in volume, sectors in spherical coordinates may have unequal volumes even when the space is partitioned into equal solid angles. This non-uniformity arises because sector volume depends on radial extent and may be further modified by finite plot boundaries and other clipping effects. Without correction, the index may partly capture variation in effective sampling volume rather than intrinsic differences in canopy structural organization. To account for this effect, DCSCI explicitly calculates the effective volume of each spherical sector and normalizes the number of points within each sector by this volume, yielding a volume normalized directional density. The resulting directional probability distribution is then evaluated using relative entropy, namely KL divergence, with respect to a domain specific uniform reference distribution. In this way, DCSCI represents the relative angular organization of canopy elements, rather than the absolute amount of occupied space, making it particularly useful for detecting differences in vertical stratification and internal organization across stands with contrasting heights or forest types.

## 5.3 Boundary sensitivity and geometric transferability

To evaluate how plot geometry affects the CSC indices, we simulated idealized, uniformly distributed cubic and cylindrical point clouds, as shown in Figs. 25a, d. The two point clouds were matched in height, horizontal dimension, defined as the cylinder diameter and cube side length, and point density; DCSCI and CE were then calculated for each point cloud (Table 5).

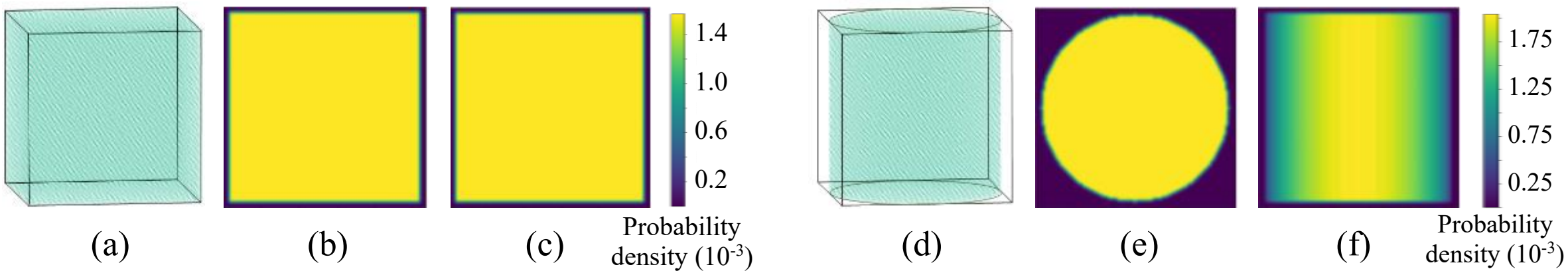

**Fig. 25.** Geometric consistency test using uniform cubic and cylindrical point clouds. (a) Uniform cubic point cloud; (b, c) probability density distributions of the cubic point cloud projected onto the XY and XZ planes, respectively; (d) uniform cylindrical point cloud; (e, f) probability density distributions of the cylinder point cloud projected onto the XY and XZ planes, respectively.

Table 5. Comparison of DCSCI and CE under cubic and cylindrical plot geometries.

| Plot geometry | $C_{struct}(b)$ | $C_{struct}(c)$ | $C_{struct}(t)$ | DCSCI | $CE_{XY}$ | $CE_{XZ}$ | $CE_{YZ}$ | CE |
| --- | --- | --- | --- | --- | --- | --- | --- | --- |
| Cube | 0.998 | 0.999 | 0.998 | 0.998 | 6.486 | 6.486 | 6.486 | 11.234 |
| Cylinder | 0.998 | 0.999 | 0.998 | 0.998 | 6.225 | 6.416 | 6.416 | 11.004 |

The results show that CE is sensitive to plot-boundary geometry. As illustrated in Fig. 25f, the lateral projection of the cylindrical point cloud exhibits an apparent distribution pattern, with higher density near the center and lower density toward the edges. This bias arises because the side-projection-based calculation of CE implicitly assumes a fixed support domain, an assumption that holds for a cubic plot but not for a cylindrical plot, where regions outside the true boundary are still included in the projected support. As a result, areas without data due to boundary truncation are misinterpreted as structurally sparse regions, leading to an underestimation of entropy.

By contrast, DCSCI remained stable because its boundary-aware spherical discretization constrains each angular sector to the actual sampling support, as formalized in Section 3.3. Unsupported space outside the cylinder is therefore excluded from the reference domain rather than interpreted as a structural gap.

This property is important in practice because forest plots are commonly established with different horizontal boundary shapes, such as circular, square, or rectangular plots, depending on survey protocols and field conditions. The geometric transferability of DCSCI therefore enhances its applicability across heterogeneous sampling configurations and provides a pathway for integration with GEDI-like footprint observations. Since the GEDI ground footprint is approximately circular, its 3D sampling support can be regarded as a cylindrical domain with finite height and fixed radius, whether represented by waveform distributions derived from rGEDI simulations or by ground point clouds matched to GEDI footprints. This compatibility makes DCSCI a suitable candidate metric for future large-area forest structural complexity mapping.

## 5.4 Terrain adaptation without height normalization

In sloping terrain, CSC indices are commonly derived from LiDAR point clouds that have been normalized for topography. This preprocessing step converts elevation to height above ground and helps remove the direct influence of terrain relief. Although individual tree heights may be largely preserved, the relative spatial arrangement of canopy elements can be altered. Previous studies have shown that topographic normalization vertically compresses and distorts plant area index profiles in mountainous forests, indicating that this operation may affect the representation of canopy structure (Liu et al., 2017).

A comparison between the original and height-normalized point clouds, both standardized to a common baseline of $Z_{min} = 0$, illustrates this potential effect (Fig. 26). After normalization, the relative positions of canopy points appeared redistributed along the vertical axis. This rearrangement produced marked changes in several descriptors. The vertical centroid of canopy points shifted from 9.014m to 6.550m, and the FHD, calculated using 1m bins, decreased from 2.43 to 2.35, suggesting a redistribution of points among height layers. Furthermore, the mean 3D nearest neighbor distance increased from 0.0528 m to 0.0541 m, corresponding to a 2.46% increase. Together, these changes imply that topographic normalization alters not only the vertical profile but also the local spatial configuration. Therefore, height normalization may introduce geometric artifacts into CSC estimates when relative 3D adjacency and gap configuration are central to the index.

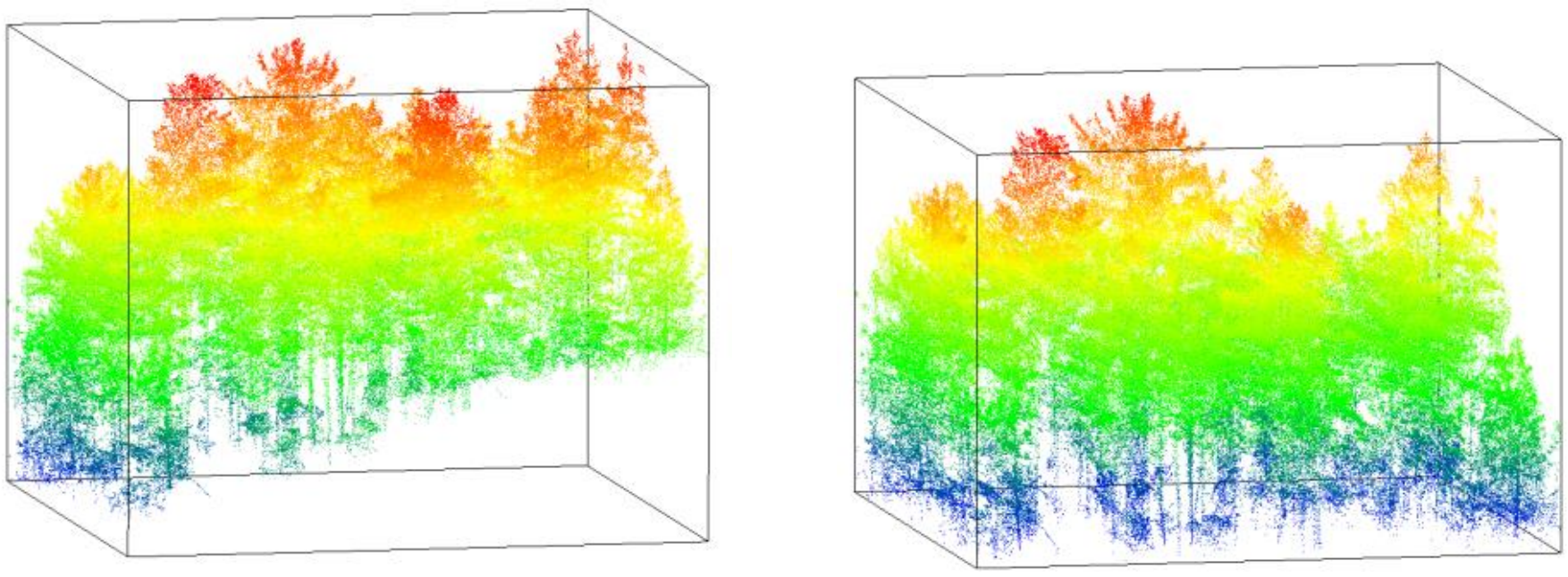

(a) (b)

**Fig. 26.** Spatial arrangement of plot point clouds under height normalization. (a) Original; (b) normalized.

DCSCI accounts for terrain effects without flattening the canopy point cloud by fitting an approximate ground plane from ground points and using this plane as an adaptive basal reference to define the effective calculation domain. This approach excludes the space below the ground surface from the calculation while preserving the original 3D arrangement of canopy points. Accordingly, sloping terrain is accommodated through the definition of the calculation domain, without deforming the point cloud geometry.

## 5.5 Limitations

Several limitations of the proposed framework should be acknowledged. First, the applicability of DCSCI across different LiDAR platforms requires further evaluation. Although this study used an iterative resampling method based on the Mann-Kendall test to reduce the effects of uneven vertical sampling, the robustness of DCSCI across multiple LiDAR platforms and acquisition configurations remains to be systematically examined. Future studies incorporating a broader range of platforms, such as terrestrial laser scanning (TLS) and backpack laser scanning (BLS), would help assess the transferability and consistency of the proposed index across platforms. Second, the terrain-adaptive treatment adopted here represents the ground surface with a fitted plane. This strategy defines the effective calculation domain without flattening the canopy point cloud and therefore preserves the original 3D arrangement of canopy elements. Nevertheless, a fitted plane is still a simplified approximation of terrain geometry. In forests with highly irregular microtopography or abrupt terrain changes, more flexible ground surface models may further improve the definition of the effective domain. Third, although DCSCI is grounded in an angular representation of canopy occupancy, its direct empirical links with ecological functions require further investigation. In this study, the index was evaluated mainly in terms of its response to structural variation and its relationships with existing structural indices. Linking DCSCI with field measurements, such as biomass, light interception, species diversity, and habitat variables, will be necessary to clarify its potential usefulness in future ecological studies.

# 6. Conclusion

This study developed DCSCI as a LiDAR-derived descriptor of canopy structural organization based on a spherical directional representation. By combining volume-corrected directional densities, vMF-based spherical KDE, domain-specific uniform reference distributions, and multi-viewpoint integration, DCSCI quantifies the evenness of canopy directional distributions while accounting for plot support and terrain geometry. The main findings are summarized as follows:

(1) DCSCI increased with horizontal density and vertical layering, and assigned higher values to shorter multilayer stands than to taller single-layer stands when internal stratification was greater. In the projection-equivalent scenes, DCSCI yielded different values despite identical CE values, providing additional information about 3D canopy arrangement. Under azimuthal rotation, its relative range did not exceed 0.040%, indicating high stability with respect to coordinate orientation.

(2) Across field plots, DCSCI showed a positive relationship with canopy cover ($R^2 = 0.50$) but retained variation when canopy cover approached saturation, indicating its ability to capture 3D structural differences beyond horizontal canopy occupancy. Comparisons with CE showed that the two indices emphasize different aspects of canopy structure. CE retains information on absolute spatial extent and is therefore closely linked to canopy height and occupied 3D space, whereas DCSCI reduces direct scale dependence and gives greater weight to relative internal canopy organization, making it useful for comparisons among stands with contrasting heights or forest types. DCSCI was strongly related to FD across the field plots ($R^2 = 0.64$), but their relationship weakened in sloping terrain. The increased correlation after recalculating DCSCI from height-normalized point clouds in the sloping plots suggests that terrain normalization can affect structural representation.

(3) The effective-domain formulation enabled DCSCI to be applied across square, rectangular, and circular sampling supports and adapted to sloping terrain without height-normalizing canopy coordinates, thereby preserving the original spatial arrangement of canopy points.

Taken together, DCSCI complements existing LiDAR-based canopy structural complexity metrics by providing a spherical directional framework. By combining directional representation with geometric adaptability across sampling supports and terrain conditions, it offers a geometrically consistent basis for comparing canopy structure across different observation settings. This framework provides a methodological pathway for the future integration of plot-scale point clouds with footprint-scale laser observations and, ultimately, for advancing larger-area characterization of CSC.

# 7. Acknowledgments

This work was supported by the National Key Research and Development Program of China [grant number 2024YFF0810400]. We thank the Xishuangbanna Tropical Botanical Garden, Chinese Academy of Sciences, and the Bubeng Work Station of the National Forest Ecosystem Research Station at Xishuangbanna, for providing the tropical rainforest LiDAR data.